%% file: main.tex
\documentclass[10pt,twocolumn,letterpaper]{article}

\usepackage[pagenumbers]{cvpr} 

\input{preamble}

\definecolor{cvprblue}{rgb}{0.21,0.49,0.74}
\usepackage[pagebackref,breaklinks,colorlinks,allcolors=cvprblue]{hyperref}

\def\confName{CVPR}
\def\confYear{2027}

\title{Pixel Perceiver: Turning Latent Video Diffusion Transformers\\into Pixel-Space Generators}

\author{%
Quan Dao\textsuperscript{1,2}\thanks{Work done during an internship at Adobe Research.}\hspace{0.45em}\quad
Mamshad Nayeem Rizve\textsuperscript{1}\quad
Prem Seetharaman\textsuperscript{1}\quad
Naji Khosravan\textsuperscript{1}
\\[0.4em]
\textsuperscript{1}Adobe Research\quad
\textsuperscript{2}Rutgers University
}

\begin{document}
\maketitle
\input{sec/0_abstract} 
\input{sec/1_intro}
\input{sec/2_related}
\input{sec/3_method}

\input{sec/4_exp}

\input{sec/5_con}
{
    \small
    \bibliographystyle{ieeenat_fullname}
    \bibliography{main}
}
\input{sec/X_suppl}


\end{document}

%% file: preamble.tex
\usepackage{microtype}

\usepackage{array}

\usepackage{tikz}
\usetikzlibrary{positioning,arrows.meta,calc,fit,backgrounds,decorations.pathreplacing}
\input{figures/system/fig_style}

%% file: figures/system/fig_style.tex
\definecolor{cblue}{HTML}{2B6CB0}   
\definecolor{corange}{HTML}{C05621} 
\definecolor{cgreen}{HTML}{2F855A}  
\definecolor{ink}{HTML}{1F2328}
\definecolor{muted}{HTML}{57606A}
\definecolor{frozen}{HTML}{D0D7DE}
\definecolor{bbfill}{HTML}{EEF1F4}
\definecolor{ppfill}{HTML}{FFF4EC}
\definecolor{cfill}{HTML}{E3EEFA}
\definecolor{mfill}{HTML}{FBE7DA}
\definecolor{nfill}{HTML}{F6F8FA}
\definecolor{gfill}{HTML}{E6F2EA}

\tikzset{
  >={Stealth[length=1.5mm,width=1.2mm]},
  every node/.style={font=\scriptsize, text=ink},
  arr/.style={->, line width=0.55pt, draw=ink},
  carr/.style={->, line width=0.55pt, draw=cblue},
  marr/.style={->, line width=0.55pt, draw=corange},
  garr/.style={->, line width=0.55pt, draw=muted, dashed},
  box/.style={draw=ink, rounded corners=1.5pt, line width=0.5pt, align=center, inner sep=1.5pt},
  frozenbox/.style={box, fill=frozen, draw=muted},
  plainbox/.style={box, fill=white, draw=muted},
  offbox/.style={box, fill=frozen, draw=muted, dashed, text=muted},
  backbone/.style={box, fill=bbfill},
  ppbox/.style={box, fill=ppfill, draw=corange, line width=0.7pt},
  newbox/.style={box, fill=gfill, draw=cgreen, line width=0.7pt},
  lab/.style={font=\footnotesize\bfseries, anchor=west},
  sub/.style={font=\scriptsize\bfseries, anchor=west},
  note/.style={font=\tiny, text=muted, align=center},
  blk/.style={box, minimum width=1.05cm, minimum height=0.42cm, font=\tiny},
  cblk/.style={blk, fill=cfill, draw=cblue},
  mblk/.style={blk, fill=mfill, draw=corange},
  dblk/.style={blk, fill=nfill, draw=ink},
  gblk/.style={blk, fill=gfill, draw=cgreen},
  small/.style={box, minimum height=0.36cm, font=\tiny, inner sep=1.2pt},
  tok/.style={minimum size=2.2mm, inner sep=0pt, line width=0.45pt},
  ctok/.style={tok, draw=cblue, fill=cblue!35},
  mtok/.style={tok, draw=corange, fill=corange!35},
  qtok/.style={tok, draw=ink, fill=white, dashed},
  otok/.style={tok, draw=cgreen, fill=cgreen!25},
  rep/.style={draw=muted, dashed, rounded corners=2pt, line width=0.4pt, inner sep=2.5pt},
  plus/.style={circle, draw=ink, line width=0.45pt, inner sep=0pt, minimum size=2.6mm, path picture={
      \draw[line width=0.45pt] (path picture bounding box.west) -- (path picture bounding box.east)
                               (path picture bounding box.north) -- (path picture bounding box.south);}},
  tmul/.style={circle, draw=ink, line width=0.45pt, inner sep=0pt, minimum size=2.6mm, path picture={
      \draw[line width=0.45pt] (path picture bounding box.north west) -- (path picture bounding box.south east)
                               (path picture bounding box.south west) -- (path picture bounding box.north east);}},
}

%% file: sec/0_abstract.tex
\begin{abstract}
Video diffusion models generate in the latent space from a separately trained autoencoder. Therefore, their outputs can never be sharper than what autoencoder reconstructs. Although generating raw pixels removes this ceiling, pixel-space models learn semantics slowly and training pixel video from scratch is extremely expensive. We instead turn a pretrained latent video model into a pixel-space model, keeping its semantic and temporal knowledge while dropping the autoencoder. Our Pixel Perceiver replaces the autoencoder and patch embedding of any latent video diffusion transformer, compressing video patches across time into one order-invariant content token for persistent appearance and a few time-anchored motion tokens for temporal changes at each spatial position. It preserves the backbone's native token layout with a token count independent of video length. Fine-tuned from MiniMax-H3, our model achieves a competitive VBench score of 84.78, outperforming the encoder-free PixelUMM while matching the visual quality of its latent counterpart and improving prompt alignment.\\
Project page: \href{https://quandao10.github.io/pixel-perceiver/}{quandao10.github.io/pixel-perceiver}
\end{abstract}

%% file: sec/1_intro.tex
\section{Introduction}
\label{sec:intro}

Latent diffusion made large-scale visual generation feasible by reducing the computational cost of operating directly in pixel space. Latent Diffusion Models (LDMs) achieve this by compressing images with a pretrained autoencoder and performing denoising in a lower-dimensional latent space~\cite{rombach2022high}. This reduction in sequence length enabled high-resolution synthesis and laid the foundation for subsequent text-to-image models~\cite{esser2024scaling, chen2023pixartalpha, xie2024sana, xie2025sana, nichol2021glide}. Diffusion Transformers (DiTs) further demonstrated the scalability of transformer backbones operating on latent patches~\cite{peebles2023scalable, ma2024sit, bao2023all, crowson2024scalable, Zheng2024MaskDiT}. This approach has also become standard in video generation, where computational demands are even greater. Models such as CogVideoX, Wan, and MiniMax compress videos using spatiotemporal autoencoders before processing them with large diffusion transformers~\cite{yang2024cogvideox,wan2025wan,minimaxai2026minimaxh3}.

Despite its efficiency and scalability, latent diffusion introduces a fundamental mismatch between reconstruction and generation objectives. The autoencoder is optimized to preserve pixel-level details, without considering whether its latent space is easy to model. In contrast, the diffusion transformer must learn to generate within this fixed representation. Latents optimized for reconstruction often contain high-frequency details that are difficult to model, while smoother, more structured latents may sacrifice reconstruction fidelity~\cite{yao2025reconstruction}. Moreover, the frozen autoencoder imposes an inherent limit on generation quality: information lost during encoding cannot be recovered by the diffusion model, regardless of its capacity. This can lead to missing fine textures, thin structures, and small text, as well as artifacts introduced by the decoder~\cite{esser2021taming}.

Recent work has sought to reduce this mismatch rather than eliminate it. EQ-VAE encourages a more equivariant latent space, DC-AE improves latent representations for faster diffusion convergence, and REPA aligns the diffusion model's internal features with those of a pretrained visual encoder. Other approaches jointly optimize the autoencoder and generator~\cite{kouzelis2025eq, chen2025dc, chen2024deep, yu2025repa}. Despite these advances, generation remains constrained by the pretrained autoencoder. This limitation is particularly pronounced in video generation, where spatiotemporal autoencoders also impose a fixed temporal compression ratio, restricting the supported frame lengths.

Another line of work removes the autoencoder entirely. Simple Diffusion and SiD2 improved pixel-space diffusion through better noise schedules, loss weighting, and architectural designs~\cite{hoogeboom2023simple,hoogeboom2025simpler}. More recently, JiT~\cite{li2026back} showed that predicting clean data ($x_0$) instead of noise or velocity~\cite{ho2020denoising,salimans2022progressive,lipman2022flow,kingma2023understanding} enables a plain Vision Transformer with large patches to train directly on pixels, without pretrained encoders or auxiliary representation losses. Other approaches, including PixelDiT, Tuna-2, and NEO-Unify, further demonstrate the potential of pixel-space generation~\cite{yu2026pixeldit,liu2026tuna,sensenova2026sensenovau1}. However, these advances have largely focused on images. Pixel-space video diffusion remains limited to relatively low resolutions~\cite{ho2022video}, while high-resolution text-to-video models continue to rely on compressed latents.

Training pixel-space video models from scratch remains challenging due to their high computational cost and slow convergence, particularly as semantic representations emerge slowly in pixel space~\cite{jiang2026empirical}. An alternative is to adapt a pretrained latent video model for direct pixel-space generation, leveraging its learned semantic and temporal priors. This approach removes the VAE reconstruction bottleneck and the mismatch between reconstruction and generation objectives, while avoiding the substantial cost of training a pixel-space video model from scratch.

Following JiT, large pixel patches reduce the spatial token count, but applying them to every video frame still produces prohibitively long sequences. To address this, we introduce the \emph{Pixel Perceiver} (Fig.~\ref{fig:architecture}), which further compresses the patch sequences across time into one order-invariant \emph{content token} and a few time-anchored \emph{motion tokens} per spatial position. This keeps the backbone's token count independent of video length. We integrate the Pixel Perceiver with MiniMax-H3~\cite{minimaxai2026minimaxh3} to explore pixel-space video generation at foundation-model scale.
\paragraph{Contributions.}
Our main contributions are summarized as follows:
\begin{itemize}
    \item \textbf{A general framework for converting latent video diffusion transformers to pixel space.}
    We replace the pretrained autoencoder and patch embedding with a Pixel Perceiver that produces tokens compatible with the original backbone in both layout and feature dimension. This allows us to reuse the pretrained DiT through fine-tuning, without modifying its architecture or training a pixel-space model from scratch.

    \item \textbf{A content--motion Pixel Perceiver for temporal compression.}
    We represent the sequence of patches at each spatial position with one order-invariant content token for persistent appearance and a small set of time-anchored motion tokens for temporal dynamics. This keeps the backbone's token count independent of video length.

    \item \textbf{An empirical study of pixel-space video generation at foundation-model scale.}
    We demonstrate the effectiveness of our approach by adapting MiniMax-H3 to direct pixel-space generation and analyzing the roles of content and motion tokens, along with key architectural choices.
\end{itemize}

%% file: sec/2_related.tex
\section{Related Work}
\label{sec:related_work}

\subsection{Pixel-Space Diffusion}
Early diffusion models, such as DDPM and ADM, generated images directly in pixel space~\cite{ho2020denoising,dhariwal2021diffusion}. Their high computational cost motivated cascaded diffusion and Latent Diffusion Models, which improve efficiency through pretrained autoencoders~\cite{ho2022cascaded,rombach2022high}. More recent work has renewed interest in pixel-space generation. Simple Diffusion and SiD2 improve noise schedules, loss weighting, and architectures for high-resolution synthesis~\cite{hoogeboom2023simple,hoogeboom2025simpler}. JiT enables a plain ViT to generate directly from large pixel patches through $\mathbf{x}_0$ prediction~\cite{li2026back}. Building on these advances, PixelDiT separates patch-level semantics from pixel-level details~\cite{yu2026pixeldit}, PixelFlow introduces coarse-to-fine prediction targets~\cite{chen2025pixelflow}, and Tuna-2 and NEO-Unify extend pixel-space generation to unified multimodal models~\cite{liu2026tuna,sensenova2026sensenovau1}. However, these advances have largely focused on images, while pixel-space video diffusion remains limited to relatively low resolutions~\cite{ho2022video,hoogeboom2025simpler}. In contrast, we adapt a pretrained video DiT for pixel-space generation at foundation-model scale.

\subsection{Video Diffusion Models}
Early video diffusion models extended image U-Nets with temporal modeling. Video Diffusion Models introduced temporal attention, Imagen Video used cascaded spatial and temporal super-resolution, and Make-A-Video transferred pretrained text-to-image knowledge to video generation~\cite{ho2022video,ho2022imagen,singer2022make}. Later, Video LDM, Stable Video Diffusion, and VideoCrafter2 adopted latent-space diffusion with spatiotemporal autoencoders~\cite{blattmann2023align,blattmann2023stable,chen2024videocrafter2}.
Modern video diffusion models typically compress videos using a 3D VAE and process the resulting latent patches with a text-conditioned DiT. Latte, Open-Sora, and W.A.L.T.\ explore different spatiotemporal attention designs~\cite{ma2024latte,opensora,gupta2024photorealistic}. CogVideoX, HunyuanVideo, Wan, and Movie Gen scale spatiotemporal transformers for high-quality video generation~\cite{yang2024cogvideox,kong2024hunyuanvideo,wan2025wan,polyak2024movie}. LTX-Video focuses on efficient latent compression~\cite{HaCohen2024LTXVideo}, while MiniMax-H3 uses a shared full-attention transformer across modalities~\cite{minimaxai2026minimaxh3}. Despite their architectural differences, these models rely on separately trained visual autoencoders, which our Pixel Perceiver aims to replace.


\subsection{Perceiver Architectures}
Perceiver uses cross-attention to compress long input sequences into a compact latent representation, where most computation is performed through self-attention~\cite{jaegle2021perceiver}. Perceiver IO extends this design with output queries for structured predictions~\cite{jaegle2022perceiveriogeneralarchitecture}, while related resamplers compress variable-length visual features into a fixed number of tokens for multimodal processing~\cite{alayrac2022flamingovisuallanguagemodel}. Building on this design, our Pixel Perceiver adapts the architecture to raw video while preserving the spatiotemporal structure of the tokens, allowing them to interface directly with a pretrained DiT (Sec.~\ref{sec:pixel_perceiver}).

%% file: sec/3_method.tex
\section{Method}
\label{sec:method}

We convert a pretrained latent video Diffusion Transformer (DiT) into a pixel-space generator by replacing its visual input and output interfaces with a Pixel Perceiver. We first describe the Pixel Perceiver (Sec.~\ref{sec:pixel_perceiver}), then its integration with the pretrained backbone (Sec.~\ref{sec:backbone_interface}) and the training objective (Sec.~\ref{sec:training}).

\begin{figure*}[t]
    \centering
    \includegraphics[width=0.9\linewidth]{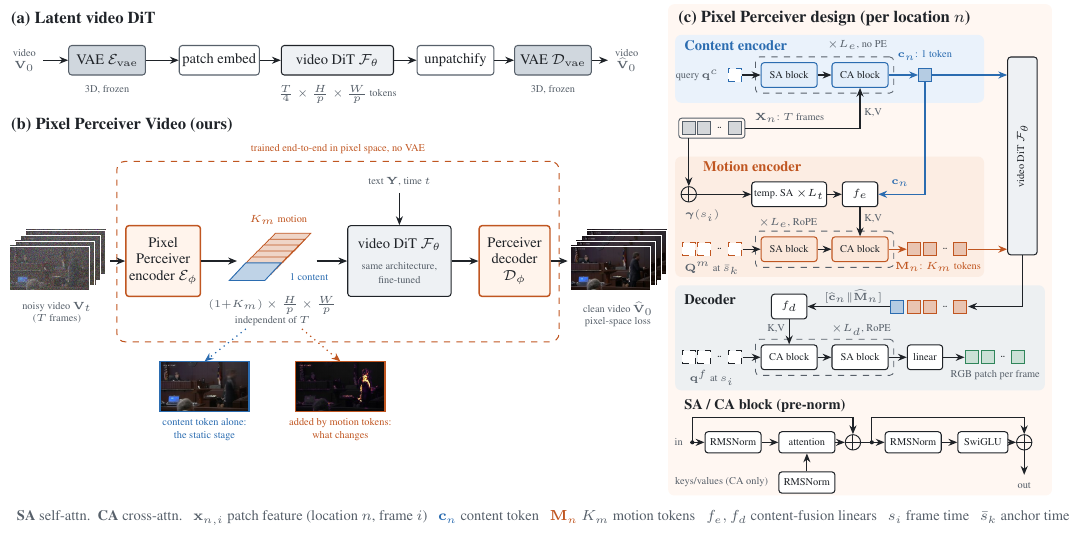}
    \caption{\textbf{Pixel Perceiver Video.}
    (a) A latent video DiT uses a pretrained 3D VAE to compress video before denoising in latent space.
    (b) Our Pixel Perceiver replaces the VAE and patch embedding, enabling direct pixel-space generation while preserving the pretrained DiT architecture.
    (c) At each spatial patch position $n$, the encoder compresses frame features into one order-invariant content token $\mathbf{c}_n$ and $K_m$ time-anchored motion tokens $\mathbf{M}_n$. The decoder combines these tokens to reconstruct an RGB patch for each output frame.}
    \label{fig:architecture}
\end{figure*}

\subsection{Pixel Perceiver}
\label{sec:pixel_perceiver}

Direct pixel-space video generation is challenging because of the large token count. For a video with $T$ frames at resolution $H\times W$, patchifying each frame with patch size $p$ produces $N_sT$ tokens, where $N_s=HW/p^2$ is the number of spatial patches per frame. For example, a 121-frame video at $480\times864$ resolution with $p=16$ produces 196,020 tokens, making direct processing by a video DiT expensive. A 3D VAE reduces this cost through spatiotemporal compression but introduces a separately trained reconstruction bottleneck.

Our Pixel Perceiver combines spatial patchification with temporal compression. At each spatial patch position $n$, it summarizes the sequence across frames into one order-invariant \emph{content token} $\mathbf c_n$ for persistent appearance and $K_m$ time-anchored \emph{motion tokens} $\mathbf M_n$ for temporal changes. The resulting backbone sequence contains $N_s(1+K_m)$ tokens, independent of the input frame count $T$.

\paragraph{Relation to Perceiver architectures.}
Perceiver and Perceiver IO compress inputs into compact latent arrays through cross-attention and decode structured outputs with queries~\cite{jaegle2021perceiver,jaegle2022perceiveriogeneralarchitecture}. Our Pixel Perceiver instead retains the spatiotemporal organization expected by a pretrained video DiT: content tokens form a 2D spatial field, while motion tokens form a 3D grid of spatial positions and temporal anchors. This enables temporal compression while retaining explicit coordinates for the backbone's positional encoding and attention.

\subsubsection{Pixel Perceiver Encoder}
\label{sec:encoder}

\paragraph{Input.}
We embed each $p\times p$ patch of the noisy video $\mathbf V_t$ into a feature of width $D$, the Perceiver dimension. Let $\mathbf x_{n,i}\in\mathbb R^D$ be the patch feature at spatial position $n$ in frame $i$. Grouping features at the same position across frames gives
\begin{equation}
\begin{gathered}
\mathbf X\in\mathbb R^{N_s\times T\times D},\\
\mathbf X_n=[\mathbf x_{n,1};\ldots;\mathbf x_{n,T}]
\in\mathbb R^{T\times D},
\end{gathered}
\end{equation}
where $[\cdot;\cdot]$ denotes stacking along the token dimension. Each $\mathbf X_n$ is processed independently with shared weights.

\paragraph{Content stream.}
\label{sec:content_stream}
A learned query $\mathbf q^c\in\mathbb R^D$ aggregates the frame features through $L_e$ layers of alternating self-attention and cross-attention:
\begin{equation}
\mathbf c_n=\mathcal E_c(\mathbf q^c,\mathbf X_n)\in\mathbb R^D.
\end{equation}
No temporal positional encoding is used in this stream, making $\mathbf c_n$ invariant to frame order. It learns to summarize persistent appearance, layout, and lighting across the clip, rather than relying on a single frame.

\paragraph{Motion stream.}
The motion stream models temporal changes conditioned on content. A temporal encoder $\mathcal E_t$ with $L_t$ self-attention blocks processes each patch sequence using sinusoidal timestamp embeddings:
\begin{equation}
\bar{\mathbf X}_n=\mathcal E_t\left(\mathbf X_n\mathbf W_t+
[\boldsymbol\gamma(s_1);\ldots;\boldsymbol\gamma(s_T)]\right),
\end{equation}
where $s_i$ is the timestamp of frame $i$ and $\mathbf W_t$ is a feature projection. Each output feature is fused with the content token:
\begin{equation}
\widetilde{\mathbf x}_{n,i}=f_e\left([\bar{\mathbf x}_{n,i}\Vert\mathbf c_n]\right),
\quad i=1,\ldots,T,
\end{equation}
where $\Vert$ denotes feature concatenation and $f_e$ is a linear projection. This gives the motion stream access to persistent appearance while modeling changes over time.
We use $K_m$ learned motion queries $\mathbf Q^m\in\mathbb R^{K_m\times D}$, assigned evenly spaced temporal anchors:
\begin{equation}
\bar s_k=s_1+\frac{k-1}{K_m-1}(s_T-s_1),
\quad k=1,\ldots,K_m.
\end{equation}
These queries aggregate the content-conditioned sequence $\widetilde{\mathbf X}_n$ through $L_e$ layers of alternating self-attention and cross-attention:
\begin{equation}
\mathbf M_n=\mathcal E_m(\mathbf Q^m,\widetilde{\mathbf X}_n)
\in\mathbb R^{K_m\times D}.
\end{equation}
Both attention operations in $\mathcal E_m$ use temporal rotary embeddings: motion queries carry anchors $\bar s_k$, and frame features carry timestamps $s_i$. We use the backbone's timestamp convention for consistent temporal coordinates.
Combining the content and motion tokens yields
\begin{equation}
\mathbf Z_n=[\mathbf c_n;\mathbf M_n]
\in\mathbb R^{(1+K_m)\times D}.
\label{eq:tokens}
\end{equation}
We add learned token-type embeddings and apply a final RMSNorm. Stacking $\mathbf Z_n$ over all $N_s$ positions gives $\mathbf Z\in\mathbb R^{N_s(1+K_m)\times D}$. Its length does not depend on $T$.

\subsubsection{Pixel Perceiver Decoder}
\label{sec:decoder}

The DiT produces one output per input token. After projection back to the Perceiver width $D$ (Sec.~\ref{sec:backbone_interface}), we split the outputs at position $n$ into $\widehat{\mathbf c}_n\in\mathbb R^D$ and $\widehat{\mathbf M}_n\in\mathbb R^{K_m\times D}$. We fuse content into each motion token to form decoder memory:
\begin{equation}
\mathbf K_n=f_d\left(
[\mathbf 1_{K_m}\widehat{\mathbf c}_n^\top\Vert\widehat{\mathbf M}_n]
\right)\in\mathbb R^{K_m\times D},
\end{equation}
where $\mathbf 1_{K_m}$ is a column vector of ones and $f_d$ is linear.
For each requested output frame, we initialize a query from a shared learned prototype $\mathbf q^f\in\mathbb R^D$:
\begin{equation}
\mathbf Q_n^f=\mathbf 1_T(\mathbf q^f)^\top\in\mathbb R^{T\times D}.
\end{equation}
The queries are distinguished by temporal rotary embeddings at frame timestamps $s_i$; memory slots use anchors $\bar s_k$. Each of the $L_d$ decoder blocks applies cross-attention to memory, followed by temporal self-attention among frame queries:
\begin{equation}
\mathbf Q_n^f\leftarrow
\mathrm{SA}\big(\mathrm{CA}(\mathbf Q_n^f,\mathbf K_n)\big).
\end{equation}
A linear head maps each output query to a $p\times p\times3$ RGB patch, and the patches are assembled into the predicted video. Because output queries share a prototype and are indexed by timestamps, the decoder can render variable numbers of frames from the same fixed-size memory.

\paragraph{Architecture details.}
All Perceiver blocks use pre-normalization, multi-head attention, and a SwiGLU MLP, each with a residual connection. Cross-attention normalizes queries and keys/values separately. We use $p=16$, $K_m=16$, $D=2048$, 16 attention heads, and $L_e=L_t=L_d=4$. The content and motion query encoders each contain $L_e$ blocks with separate parameters.

\subsection{Adapting a Latent Video DiT to Pixel Space}
\label{sec:backbone_interface}

\paragraph{Starting point.}
A typical latent video DiT~\cite{yang2024cogvideox,kong2024hunyuanvideo,wan2025wan} encodes an RGB video $\mathbf V_0\in[-1,1]^{T\times H\times W\times3}$ with a pretrained 3D autoencoder $\mathcal E_{\mathrm{vae}}$, patchifies its latents, processes the resulting tokens with a text-conditioned transformer $\mathcal F_\theta$, and reconstructs the video with $\mathcal D_{\mathrm{vae}}$. Common autoencoders compress by roughly $4\times$ in time and $8\times$ in each spatial dimension. Despite architectural differences, these backbones return spatiotemporally indexed token sequences.

\paragraph{Swapping the interface.}
We retain the pretrained DiT $\mathcal F_\theta$ and replace its visual input and output interfaces. The Pixel Perceiver encoder $\mathcal E_\phi$ replaces the VAE encoder and patch embedding, while decoder $\mathcal D_\phi$ replaces unpatchification and the VAE decoder. Here $\phi$ collectively denotes the Perceiver parameters.
The Perceiver output $\mathbf Z$ is projected from width $D$ to backbone width $d$:
\begin{equation}
\mathbf Z^v=\mathbf Z\mathbf W_{\mathrm{in}}
\in\mathbb R^{N_s(1+K_m)\times d}.
\end{equation}
Each token retains the spatial coordinates of its patch. A motion token uses its anchor $\bar s_k$ as its temporal coordinate, while a content token uses a fixed reference time. Thus, the backbone receives $1+K_m$ temporal slots over an $H/p\times W/p$ spatial grid. With text embeddings $\mathbf Y$ and diffusion time $t$, its projected output is
\begin{equation}
\widehat{\mathbf Z}=\mathcal F_\theta(\mathbf Z^v,\mathbf Y,t)
\mathbf W_{\mathrm{out}}
\in\mathbb R^{N_s(1+K_m)\times D}.
\end{equation}
The backbone's attention, text-conditioning mechanism, and timestep modulation remain architecturally unchanged, although its parameters are fine-tuned. We use the MiniMax-H3 transformer~\cite{minimaxai2026minimaxh3}, which employs full attention over packed text and video tokens, timestep-conditioned AdaLN-Zero, and 3D rotary positional embeddings.

\subsection{Training}
\label{sec:training}

\paragraph{From velocity to clean-video prediction.}
Flow matching~\cite{lipman2022flow,esser2024scaling,ma2024latte,dao2023flow} interpolates between clean video $\mathbf V_0$ and Gaussian noise $\boldsymbol\epsilon\sim\mathcal N(\mathbf0,\mathbf I)$:
\begin{equation}
\mathbf V_t=(1-t)\mathbf V_0+t\boldsymbol\epsilon,
\qquad
\mathbf u_t=\boldsymbol\epsilon-\mathbf V_0.
\end{equation}
Here $t\in[0,1]$ is the diffusion time, distinct from the video-frame timestamps $s_i$. Latent video DiTs typically learn to predict velocity $\mathbf u_t$. We instead fine-tune for clean-video ($\mathbf x_0$) prediction, following evidence that this target helps train large-patch pixel-space diffusion models~\cite{li2026back}. It also supports perceptual losses on the predicted RGB video. For $t>0$, the predicted velocity is recovered as
\begin{equation}
\widehat{\mathbf u}_\theta=
\frac{\mathbf V_t-\widehat{\mathbf V}_0}{t}.
\end{equation}
Thus, velocity and clean-video predictions are algebraically related given the noisy input and diffusion time; this does not by itself guarantee identical optimization behavior.

\paragraph{Objective.}
We jointly train the Pixel Perceiver and fine-tune the pretrained backbone. The model predicts a clean RGB video from $\mathbf V_t$:
\begin{equation}
\widehat{\mathbf V}_0=\mathcal D_\phi\big(\mathcal F_\theta(\mathcal E_\phi(\mathbf V_t)
\mathbf W_{\mathrm{in}}, \mathbf Y,t)\mathbf W_{\mathrm{out}}\big).
\label{eq:ppv}
\end{equation}
The loss combines squared pixel error and perceptual distances on sampled frames:
\begin{equation}
\mathcal L_{\mathrm{pix}}=\|\widehat{\mathbf V}_0-\mathbf V_0\|_2^2,
\end{equation}
\begin{equation}
\mathcal L_{\mathrm{perc}}=0.1\,\mathcal L_{\mathrm{LPIPS}}+
0.01\,\mathcal L_{\mathrm{DINOv2}},
\end{equation}
\begin{equation}
\mathcal L=\mathbb E_{\mathbf V_0,\boldsymbol\epsilon,t}\left[
\mathcal L_{\mathrm{pix}}+
\mathbb 1[t\leq0.7]\mathcal L_{\mathrm{perc}}\right].
\end{equation}
LPIPS~\cite{zhang2018unreasonable} and DINOv2~\cite{oquab2023dinov2} losses are applied only at low and moderate noise levels, where clean-video predictions are more informative for perceptual supervision. Diffusion times are sampled with a resolution-dependent shift factor
\begin{equation}
\alpha=\min\left(\sqrt{\frac{HW\min(T,4)}{8192}},6\right),
\end{equation}
which favors higher noise levels for larger inputs~\cite{esser2024scaling,hoogeboom2023simple,hoogeboom2025simpler}. We initialize the DiT from the pretrained latent model and the Pixel Perceiver randomly.

%% file: sec/4_exp.tex
\section{Experiment}
\label{sec:exp}

\subsection{Experimental Setup}
\label{sec:setting}

\paragraph{Data.}
We train on an internal collection of videos and images,
filtering out corrupted or blurry samples, extreme aspect
ratios ($>3{:}1$), and videos with source frame rates below
23\,fps. Each sample is paired with a structured caption
describing content, motion, and style. We apply caption
dropout with ratio 0.05 to enable classifier-free
guidance.

\paragraph{Training details.}
We build Pixel Perceiver Video (PPV) on
MiniMax-H3~\cite{minimaxai2026minimaxh3}, initializing
the DiT backbone and text encoder from the pretrained
latent model while training the 1.44B-parameter Pixel
Perceiver from scratch. The text encoder remains frozen.
Training proceeds in two stages. We first train for 35k
steps on 32 H200 GPUs using $432\times240$ videos at
6 and 12\,fps, with clips up to 10 seconds, alongside
512-pixel images. We then continue for 4k steps, primarily
using $864\times480$ videos at 12 and 24\,fps and
1024-pixel images, while retaining a small proportion of
$432\times240$ videos.
Both stages use AdamW with a learning rate of
$1.5\times10^{-5}$, 1k warm-up steps, weight decay
0.01, and gradient clipping at 1. We train in bf16
with an exponential moving average (EMA) decay of
0.999, following the objective and timestep sampling
strategy in Sec.~\ref{sec:training}.

\paragraph{Evaluation.}
We evaluate on VBench~\cite{huang2024vbench} using
944 prompts across 16 dimensions with the official
scoring weights. We rewrite the original prompts into the structured caption format used during training. For PPV-H3, we generate one video per prompt at $864\times480$ resolution, 61 frames, and 12\,fps, using 35 Euler steps, classifier-free guidance (CFG) of 4.5, flow shift 18, and an empty negative prompt. We evaluate the released MiniMax-H3 using its official sampling settings (50 NFEs) and prompt enhancement at $896\times512$ resolution and 24\,fps.

\subsection{Main Results}
\label{sec:main_results}

\input{sec/4_vbench_tables}

Tabs.~\ref{tab:vbench1} and~\ref{tab:vbench2} compare
PPV-H3 with existing text-to-video and unified models
across all 16 VBench dimensions. Baseline results are
taken from the original papers as collected by
PixelUMM~\cite{wei2026pixelumm}. We also compare
PPV-H3 with its pretrained latent counterpart,
MiniMax-H3.

\paragraph{Competitive pixel-space generation.}
PPV-H3 achieves a competitive VBench Total score of 84.78 without a video autoencoder, outperforming the encoder-free PixelUMM (83.24) and latent models such as Wan2.2-T2V (84.23) and Wan2.1-T2V (83.69). It also slightly surpasses its latent counterpart, MiniMax-H3 (84.45), demonstrating strong pixel-space generation performance with a pretrained video DiT. Evaluating MiniMax-H3 at 12\,fps yields a similar score of 84.41 to its 24\,fps result (84.45), suggesting limited sensitivity to frame rate.

\paragraph{Semantic alignment.}
Compared with MiniMax-H3, PPV-H3 improves the
Semantic score from 82.35 to 83.60, with gains in
scene ($+6.3$), multiple objects ($+5.0$),
color ($+1.4$), and object class ($+1.3$).
Human action reaches 100.0, while spatial
relationships decrease by 5.6 points.

\paragraph{Visual quality.}
PPV-H3 achieves comparable visual quality to MiniMax-H3 (85.07 vs.\ 84.98), with gains in dynamic degree ($+6.9$), background consistency ($+2.1$), and imaging quality ($+1.3$), but slight decreases in motion smoothness ($-1.4$), aesthetic quality ($-1.2$), and temporal flickering ($-0.3$). These results demonstrate that pixel-space generation maintains competitive visual quality while improving semantic alignment.

\input{sec/4_qualitative}

\subsection{Ablation Studies}
\label{sec:ablation}

\input{sec/4_ablation_content}

%% file: sec/4_vbench_tables.tex
\begin{table*}[t]
\centering
\scriptsize
\setlength{\tabcolsep}{3.2pt}
\begin{tabular}{@{}ll cc cccccccc@{}}
\toprule
Model & Size & Quality & Semantic & Subj.\ cons. & Bkg.\ cons. & Temp.\ flicker & Motion smooth. & Dynamic deg. & Aesthetic & Imaging & Object class \\
\midrule
\multicolumn{12}{@{}l}{\emph{T2V models}} \\
CogVideoX & 5B & 82.75 & 77.04 & 96.23 & 96.52 & 98.66 & 96.92 & 70.97 & 61.98 & 62.90 & 85.23 \\
Kling & -- & 83.39 & 75.68 & 98.33 & 97.60 & 99.30 & 99.40 & 46.94 & 61.21 & 65.62 & 87.24 \\
Open-Sora-2.0 & 11B & 82.10 & 80.14 & 98.75 & 98.00 & 99.40 & 99.49 & 20.74 & 64.33 & 65.62 & 94.50 \\
Gen-3 & -- & 84.11 & 75.17 & 97.10 & 96.62 & 98.61 & 99.23 & 60.14 & 63.34 & 66.82 & 87.81 \\
Step-Video-T2V & 30B & 84.46 & 71.28 & 98.05 & 97.67 & 99.40 & 99.08 & 53.06 & 61.23 & 70.63 & 80.56 \\
HunyuanVideo & 13B & 85.07 & 76.88 & 97.22 & 97.60 & 99.39 & 99.05 & 71.94 & 60.28 & 67.24 & 83.48 \\
Wan2.1-T2V & 14B & 85.59 & 76.11 & 97.52 & 98.09 & 99.46 & 98.30 & 65.46 & 66.07 & 69.43 & 86.28 \\
Wan2.2-T2V$^\dagger$ & A14B & 85.42 & 79.50 & 97.29 & 97.39 & 99.22 & 98.16 & 61.02 & 67.22 & 71.75 & 94.06 \\
\midrule
\multicolumn{12}{@{}l}{\emph{Unified models}} \\
Show-o2 & 1.5B+0.5B & 82.10 & 78.31 & 97.28 & 96.78 & 97.68 & 98.25 & 40.83 & 65.15 & 67.06 & 94.81 \\
TUNA & 1.5B+? & 84.32 & 83.04 & 95.99 & 96.72 & 98.02 & 98.33 & 69.39 & 65.88 & 66.83 & 95.41 \\
UniVideo$^\dagger$ & 7B+13B & 84.36 & 79.96 & 96.57 & 96.66 & 99.29 & 99.15 & 49.72 & 68.68 & 67.32 & 94.59 \\
PixelUMM$^\dagger$ & 8B MoT & 84.10 & 79.80 & 95.05 & 97.15 & 99.45 & 98.70 & 64.44 & 61.58 & 67.63 & 95.57 \\
\midrule
\multicolumn{12}{@{}l}{\emph{Same backbone: latent vs.\ pixel}} \\
MiniMax-H3$^\dagger$ (latent) & 36B & 84.98 & 82.35 & \textbf{95.04} & 95.67 & \textbf{99.82} & \textbf{99.12} & 75.00 & \textbf{62.68} & 66.50 & 97.23 \\
\textbf{PPV-H3$^\dagger$ (pixel, ours)} & 35B & \textbf{85.07} & \textbf{83.60} & 94.68 & \textbf{97.81} & 99.53 & 97.75 & \textbf{81.94} & 61.49 & \textbf{67.84} & \textbf{98.50} \\
\bottomrule
\end{tabular}
\caption{\textbf{VBench, part 1.} $^\dagger$: rewritten prompts. Baselines from~\cite{wei2026pixelumm} and the original papers. Sizes exclude the shared frozen text encoder; MiniMax-H3's 36B includes its 2.60B video autoencoder, which PPV-H3 replaces with the 1.44B Pixel Perceiver.}
\label{tab:vbench1}
\end{table*}

\begin{table*}[t]
\centering
\scriptsize
\setlength{\tabcolsep}{3.4pt}
\begin{tabular}{@{}ll cccccccc c@{}}
\toprule
Model & Size & Multi.\ objects & Human action & Color & Spatial rel. & Scene & Appear.\ style & Temp.\ style & Overall cons. & \textbf{Total} \\
\midrule
\multicolumn{11}{@{}l}{\emph{T2V models}} \\
CogVideoX & 5B & 62.11 & 99.40 & 82.81 & 66.35 & 53.20 & 24.91 & 25.38 & 27.59 & 81.61 \\
Kling & -- & 68.05 & 93.40 & 89.90 & 73.03 & 50.86 & 19.62 & 24.17 & 26.42 & 81.85 \\
Open-Sora-2.0 & 11B & 77.72 & 95.40 & 85.98 & 76.18 & 52.71 & 22.98 & 25.91 & 27.57 & 81.71 \\
Gen-3 & -- & 53.64 & 96.40 & 80.90 & 65.09 & 54.57 & 24.31 & 24.71 & 26.69 & 82.32 \\
Step-Video-T2V & 30B & 50.55 & 94.00 & 88.25 & 71.47 & 24.38 & 23.17 & 26.01 & 27.12 & 81.83 \\
HunyuanVideo & 13B & 66.71 & 94.40 & 89.79 & 72.13 & 54.46 & 22.21 & 24.52 & 26.95 & 83.43 \\
Wan2.1-T2V & 14B & 69.58 & 95.40 & 88.59 & 75.39 & 45.75 & 22.64 & 23.19 & 25.91 & 83.69 \\
Wan2.2-T2V$^\dagger$ & A14B & 82.10 & 96.40 & 87.43 & 78.39 & 56.80 & 20.39 & 23.64 & 26.12 & 84.23 \\
\midrule
\multicolumn{11}{@{}l}{\emph{Unified models}} \\
Show-o2 & 1.5B+0.5B & 76.01 & 95.20 & 80.89 & 62.61 & 57.67 & 23.29 & 25.27 & 27.00 & 81.34 \\
TUNA & 1.5B+? & 92.31 & 97.50 & 87.67 & 78.12 & 58.59 & 23.18 & 24.68 & 27.71 & 84.06 \\
UniVideo$^\dagger$ & 7B+13B & 82.06 & 97.40 & 82.83 & 76.43 & 48.74 & 24.92 & 25.06 & 26.38 & 83.48 \\
PixelUMM$^\dagger$ & 8B MoT & 76.75 & 97.40 & 84.26 & 68.11 & 53.94 & 23.68 & 25.84 & 27.90 & 83.24 \\
\midrule
\multicolumn{11}{@{}l}{\emph{Same backbone: latent vs.\ pixel}} \\
MiniMax-H3$^\dagger$ (latent) & 36B & 83.61 & 99.00 & 80.49 & \textbf{79.83} & 56.25 & 23.09 & \textbf{26.59} & \textbf{28.64} & 84.45 \\
\textbf{PPV-H3$^\dagger$ (pixel, ours)} & 35B & \textbf{88.64} & \textbf{100.00} & \textbf{81.85} & 74.26 & \textbf{62.50} & \textbf{24.10} & 25.93 & 28.23 & \textbf{84.78} \\
\bottomrule
\end{tabular}
\caption{\textbf{VBench, part 2.} Same models and notation as Tab.~\ref{tab:vbench1}.}
\label{tab:vbench2}
\end{table*}

%% file: sec/4_qualitative.tex
\subsection{What Removing the Autoencoder Changes}
\label{sec:qualitative}

\begin{table}[t]
\centering
\small
\begin{tabular}{lcc}
\toprule
preserved on probe clips & VAE & Perceiver \\
\midrule
printed text, 6\,px glyphs      & 0.63 & \textbf{0.66} \\
printed text, 36\,px glyphs     & \textbf{0.95} & 0.91 \\
thin $1$--$3$\,px lines \emph{kept} & 77.4\% & \textbf{100\%} \\
colour (chroma)                 & 0.98 & 0.98 \\
\bottomrule
\end{tabular}
\caption{\textbf{Preservation of fine details.}
Comparison of MiniMax-H3 VAE reconstruction and
PPV-H3 one-step prediction at $\sigma=0.05$
on synthetic probes. Higher values indicate
better preservation.}
\label{tab:vae_ceiling}
\end{table}

\begin{figure*}[t]
\centering
\includegraphics[width=0.9\linewidth]{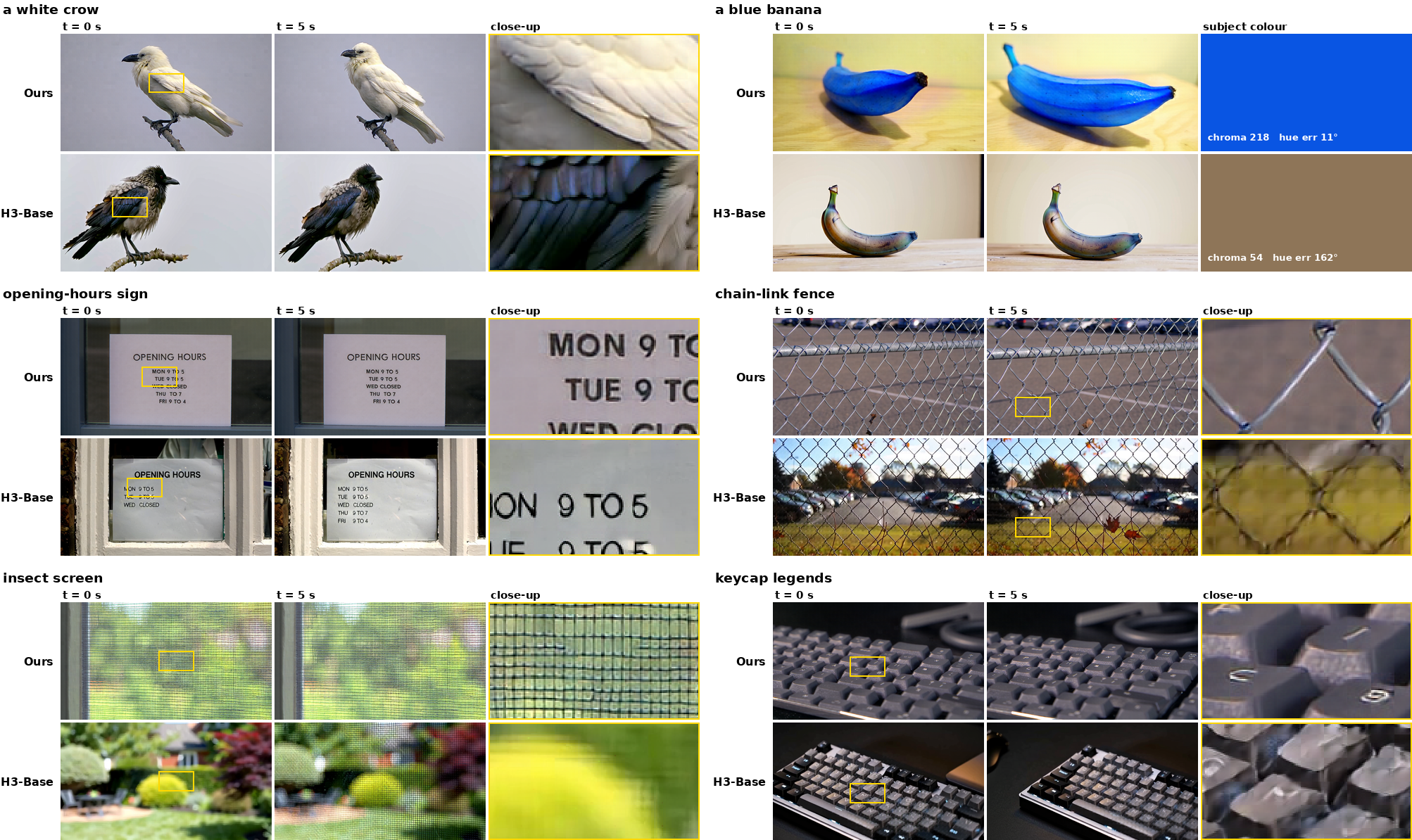}
\caption{\textbf{Qualitative comparison with MiniMax-H3.}
PPV-H3 (top) and its latent counterpart
(bottom). Each example shows the first and
last frames of a 5-second video, alongside
a $3\times$ crop or measured subject color.}
\label{fig:qualitative}
\end{figure*}

\paragraph{Reconstruction limits.}
We examine the reconstruction bottleneck of the MiniMax-H3 video autoencoder using synthetic clips containing text (6--36 pixels), saturated colors under slow camera motion, and thin lines (1--3 pixels) moving at sub-pixel increments. As shown in Tab.~\ref{tab:vae_ceiling}, the autoencoder preserves 95\% of the contrast for 36-pixel text but only 63\% for 6-pixel text. It also loses 22.6\% of thin lines, while preserving the positions of surviving lines within 0.07 pixels, suggesting that fine structures are discarded rather than blurred. Color is largely preserved. In comparison, PPV-H3 retains all thin lines and better preserves small-text contrast, while the autoencoder performs better on larger text. PPV-H3 is evaluated using one-step prediction at $\sigma=0.05$, rather than direct reconstruction.

\paragraph{Generation quality.}
We further compare PPV-H3 with its latent
counterpart on 5-second videos at $864\times480$
resolution (Fig.~\ref{fig:qualitative}). Both
models use 50 sampling steps, with CFG 4 and
shift 18 for PPV-H3, and CFG 6 and shift 12
for MiniMax-H3. Each model uses its respective
training caption format.

\paragraph{Text rendering.}
PPV-H3 also shows improved consistency in
repeated characters. In the opening-hours
example in Fig.~\ref{fig:qualitative}, it
renders both instances of the digit
\texttt{9} consistently, while the latent
model renders the second as an \texttt{8}.

\paragraph{Color and fine structures.}
PPV-H3 follows unusual color prompts more accurately than MiniMax-H3, matching the requested hue within $40^\circ$ in 7/7 measurable cases versus 2/7. For example, its blue banana has an $11^\circ$ hue error compared with $162^\circ$ for MiniMax-H3. PPV-H3 also produces $2$--$3\times$ higher subject chroma on a separate prompt set and better preserves fine structures, including chain-link fences, keyboard legends, and insect screens.

%% file: sec/4_ablation_content.tex
\begin{figure*}[!t]
\centering
\includegraphics[width=0.90\linewidth]{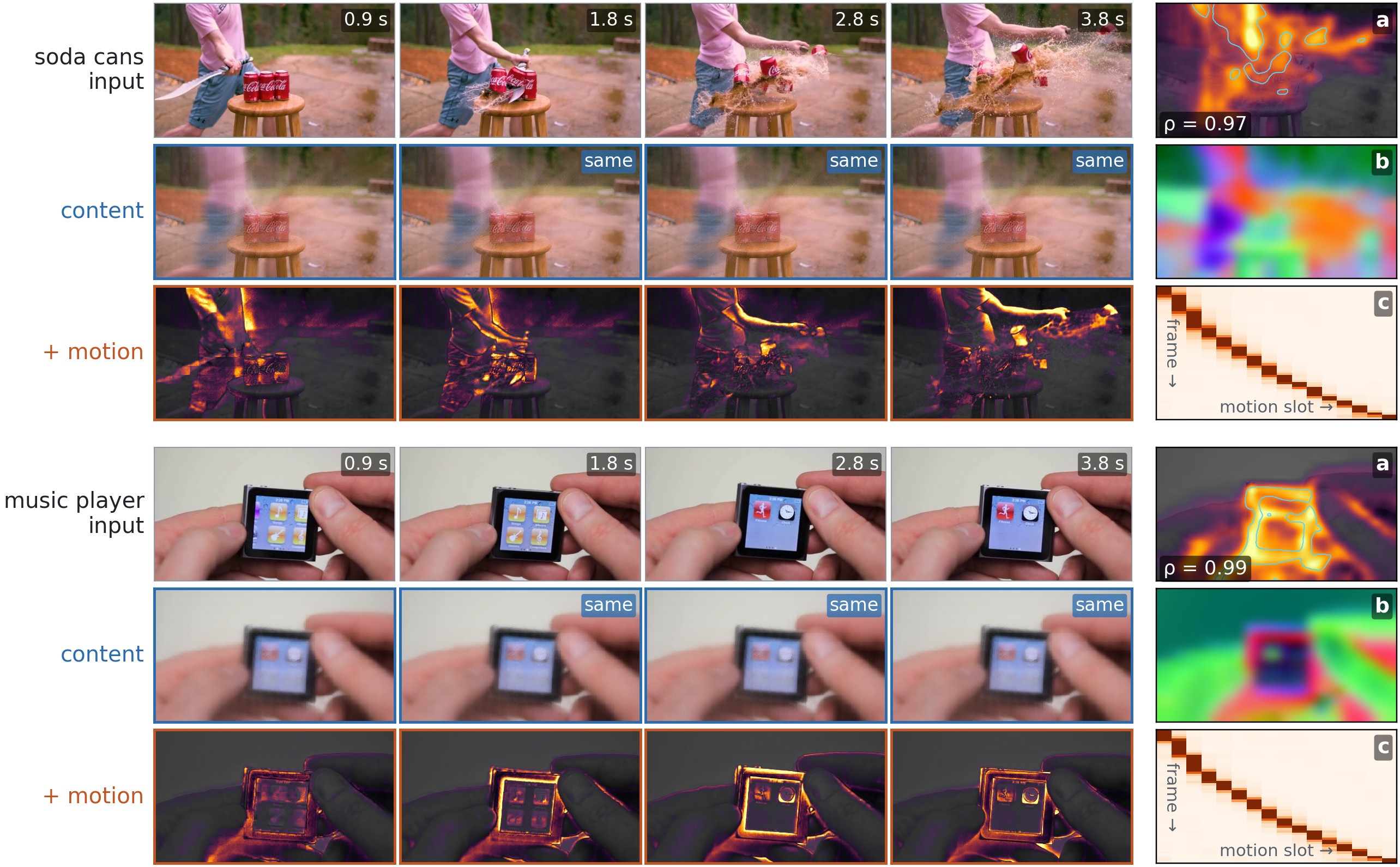}
\caption{\textbf{What the content and motion tokens hold.} Rows: input, content
alone, and what motion adds. Right: (a)~motion change without motion;
(b)~content PCA; (c)~decoder attention to motion slots. See
Sec.~\ref{sec:supp_fig3a}.}
\label{fig:abl_anatomy}
\end{figure*}

\begin{table*}[!t]
\centering
\small
\setlength{\tabcolsep}{5pt}
\begin{tabular}{@{}l ccc ccc c cc@{}}
\toprule
& \multicolumn{3}{c}{Val.\ loss $\Delta$ (\%) $\downarrow$}
& \multicolumn{3}{c}{VBench $\uparrow$}
& UnifiedReward $\uparrow$
& \multicolumn{2}{c}{Content change $\downarrow$} \\
\cmidrule(lr){2-4}\cmidrule(lr){5-7}\cmidrule(lr){8-8}\cmidrule(l){9-10}
Content token & 29\,f & 57\,f & 113\,f & Total & Quality & Semantic & mean (1--5) & shuffle & freeze \\
\midrule
First frame       & $+8.7$ & $+5.2$ & $+5.8$ & 81.52 & 81.55 & 81.41 & 2.995 & 0.440 & 0.334 \\
Learned keyframe  & $+3.6$ & $-0.4$ & $+2.0$ & 82.00 & \textbf{82.24} & 81.05 & 3.006 & 0.225 & 0.332 \\
\textbf{Soft blend (ours)} & \textbf{0} & 0 & \textbf{0} & \textbf{82.11} & 82.18 & \textbf{81.81} & \textbf{3.020} & \textbf{0.005} & \textbf{0.047} \\
\bottomrule
\end{tabular}
\caption{\textbf{Content-token design} (step 40k; best in bold). \emph{Val.\ loss
$\Delta$}: validation loss relative to the soft blend, averaged over steps
35k--40.5k on 29-, 57-, and 113-frame clips.}
\label{tab:abl_content}
\end{table*}

\paragraph{Content-token design.}
We compare our order-invariant soft blend (Sec.~\ref{sec:content_stream}) with two alternatives: first-frame content and a learned keyframe selected using straight-through Gumbel-softmax~\cite{jang2016categorical}. We use an internal 14.4B mixture-of-experts video DiT (4.4B active parameters, 32 layers, width 2048), initialized from a pretrained latent model following the same conversion strategy as PPV-H3, with a frozen Qwen3-VL-8B text encoder. All variants differ only in content-token design and are trained at $432\times240$ resolution and evaluated at step 40k.

\paragraph{Generation quality.}
We evaluate all variants on 944 VBench prompts using identical sampling settings and seeds (shift 6, CFG 3.5), alongside UnifiedReward-2.0~\cite{wang2025unified} for alignment, physics, and style. As shown in Tab.~\ref{tab:abl_content}, soft blending achieves the best VBench Total (82.11), Semantic (81.81), and UnifiedReward (3.020) scores. Compared with first-frame content, it improves VBench Total by 0.59 points, subject consistency from 90.96 to 92.64, and all UnifiedReward dimensions ($p=4\times10^{-8}$, paired Wilcoxon test). It also outperforms the learned keyframe on Total and Semantic, with comparable Quality.

\paragraph{Content and motion representations.}
Fig.~\ref{fig:abl_anatomy} visualizes content and motion representations on real videos at $\sigma=0.2$. Content-only decoding produces a static scene, preserving appearance while averaging out moving subjects. PCA further shows that content features distinguish objects from the background. Motion tokens capture temporal changes, particularly in moving regions such as a swinging machete or turning fingers ($\rho=0.94$ across eight clips), while content tokens change much less (4.7\% vs.\ 30\%). Decoder attention also aligns closely with temporal anchors, with a correlation of 0.997 between output-frame timestamps and attended motion slots. Sec.~\ref{sec:supp_fig3a} defines each of these quantities.

\paragraph{Tokenizer design.}
\begin{figure}[t]
    \centering
    \includegraphics[width=0.88\linewidth]{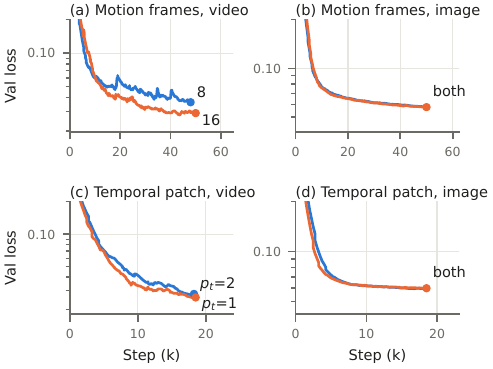}
    \caption{\textbf{Tokenizer ablations.}
Validation loss for motion-token count (top) and temporal patch size (bottom)}
    \label{fig:tokenizer}
\end{figure}
We study the effects of motion-token count and temporal patch size (Fig.~\ref{fig:tokenizer}). Increasing the motion-token count from $K_m=8$ to $16$ reduces video validation loss by 31\%, 14\%, and 13\% for 29-, 57-, and 113-frame clips at step 48k, respectively, with no change in image loss. Similarly, using individual frames ($p_t=1$) instead of two-frame patches ($p_t=2$) reduces video loss by 11--13\% across clip lengths, while image loss remains unchanged. Both settings preserve the fixed backbone token count of $N_s(1+K_m)$, independent of video length.

\noindent\textbf{Note.} The appendix includes additional qualitative comparisons of content-token designs, video generation with varying frame counts, and multi-scene generation results.

%% file: sec/5_con.tex
\section{Conclusion}
\label{sec:conclusion}
We introduce Pixel Perceiver, which replaces the autoencoder and patch embedding of a pretrained latent video DiT with a content--motion representation that preserves the backbone's token layout while keeping the token count independent of video length. Applied to MiniMax-H3, our approach achieves a VBench score of 84.78, with competitive visual quality and improved prompt alignment. Our analysis further shows that content and motion tokens capture persistent appearance and temporal changes, respectively. 

\paragraph{LLM Usage Statement.} We used Claude to assist with coding and implementation, and ChatGPT to improve the clarity and readability of the manuscript. All technical contributions, experimental results, and scientific conclusions were developed and verified by the authors.

%% file: sec/X_suppl.tex
\clearpage
\setcounter{page}{1}
\maketitlesupplementary
\appendix

\newlength{\suppnumw}\setlength{\suppnumw}{1.8em}
\newcommand{\suppentry}[1]{%
  \par\addvspace{0.35ex}%
  \hangindent\suppnumw\hangafter1\noindent
  \makebox[\suppnumw][l]{\ref{#1}}%
  \nameref{#1}\nobreak\ \dotfill\ \pageref{#1}\par}
\section*{Contents}
\begingroup
\setlength{\parskip}{0pt}\setlength{\parindent}{0pt}
\suppentry{sec:supp_detailhead}
\suppentry{sec:supp_metrics}
\suppentry{sec:supp_why_cm}
\suppentry{sec:supp_abl}
\suppentry{sec:supp_length}
\suppentry{sec:supp_motion_scene}
\suppentry{sec:supp_gallery}
\suppentry{sec:supp_patchify}
\suppentry{sec:supp_impl}
\endgroup
\medskip

%
%
\section{Detail Head}
\label{sec:supp_detailhead}

This section investigates the design of the output head for pixel-space video generation. We show that a hierarchical convolutional head substantially reduces patch-grid artifacts and improves generation quality, increasing the VBench Total score from $84.78$ to $85.25$.

\begin{table}[!htb]
\centering
\small
\setlength{\tabcolsep}{3pt}
\begin{tabular}{@{}lccc@{}}
\toprule
Dimension & MiniMax-H3 & Main & Detail head \\
\midrule
Subject consistency    & 95.04 & 94.68 & \textbf{95.11} \\
Background consistency & 95.67 & 97.81 & \textbf{98.50} \\
Temporal flickering    & \textbf{99.82} & 99.53 & 99.51 \\
Motion smoothness      & \textbf{99.12} & 97.75 & 98.39 \\
Dynamic degree         & 75.00 & \textbf{81.94} & 79.17 \\
Aesthetic quality      & \textbf{62.68} & 61.49 & 61.22 \\
Imaging quality        & 66.50 & \textbf{67.84} & 67.29 \\
Object class           & 97.23 & \textbf{98.50} & 97.39 \\
Multiple objects       & 83.61 & \textbf{88.64} & 84.22 \\
Human action           & 99.00 & \textbf{100.00} & 98.00 \\
Colour                 & 80.49 & 81.85 & \textbf{85.06} \\
Spatial relationship   & 79.83 & 74.26 & \textbf{91.26} \\
Scene                  & 56.25 & 62.50 & \textbf{64.32} \\
Appearance style       & 23.09 & \textbf{24.10} & 23.76 \\
Temporal style         & \textbf{26.59} & 25.93 & 25.68 \\
Overall consistency    & \textbf{28.64} & 28.23 & 28.37 \\
\midrule
Quality                & 84.98 & 85.07 & \textbf{85.28} \\
Semantic               & 82.35 & 83.60 & \textbf{85.09} \\
\textbf{Total}         & 84.45 & 84.78 & \textbf{85.25} \\
\bottomrule
\end{tabular}
\caption{\textbf{Full VBench, detail head vs.\ the main model}, with the
latent MiniMax-H3 baseline of Tabs.~\ref{tab:vbench1}--\ref{tab:vbench2} for
reference. All 944 prompts. The detail head is sampled at CFG $3$ / shift
$18$ with $25$ Euler steps. Bold marks the best of the three.}
\label{tab:supp_detailhead_vbench}
\end{table}

\subsection{The artifact}

Our original output head independently projects each decoder token into
a $16{\times}16$ RGB patch. This patch-wise reconstruction can introduce
visible discontinuities at patch boundaries, resulting in regular
grid artifacts.

\begin{figure*}[t]
\centering
\scriptsize
\setlength{\tabcolsep}{1.5pt}
\begin{tabular}{@{}cccc@{}}
\multicolumn{2}{c}{\textbf{MiniMax-H3}} & \multicolumn{2}{c}{\textbf{PPV-H3 (ours)}}\\
frame & \textcolor{red}{$3\times$ crop} & frame & \textcolor{red}{$3\times$ crop}\\[2pt]
\multicolumn{4}{c}{\textit{Keyboard legends}}\\[1pt]
\includegraphics[width=0.243\linewidth]{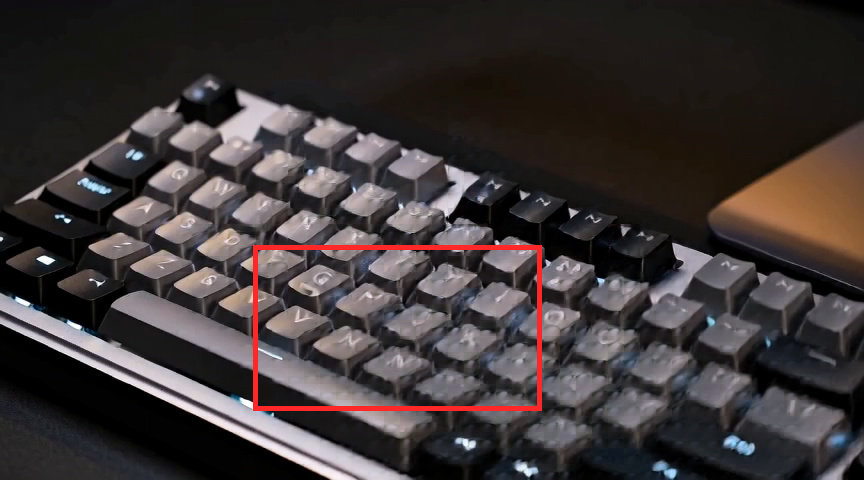} &
\includegraphics[width=0.243\linewidth]{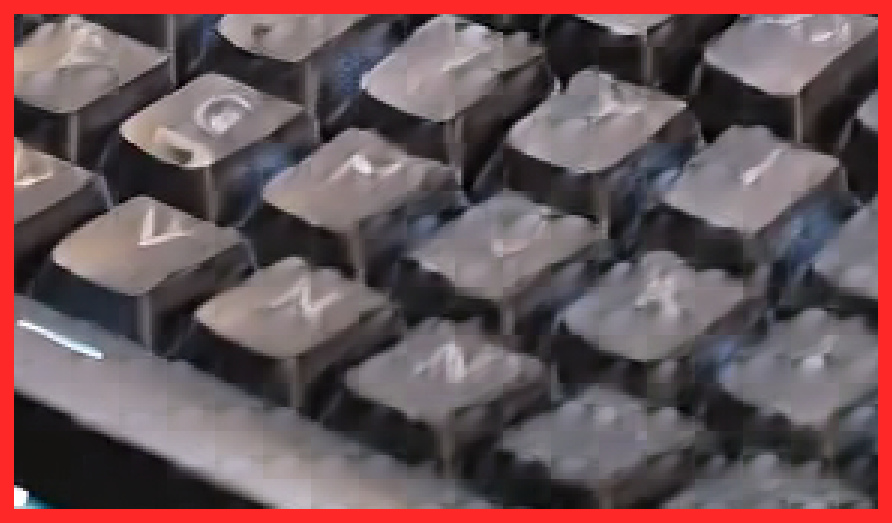} &
\includegraphics[width=0.243\linewidth]{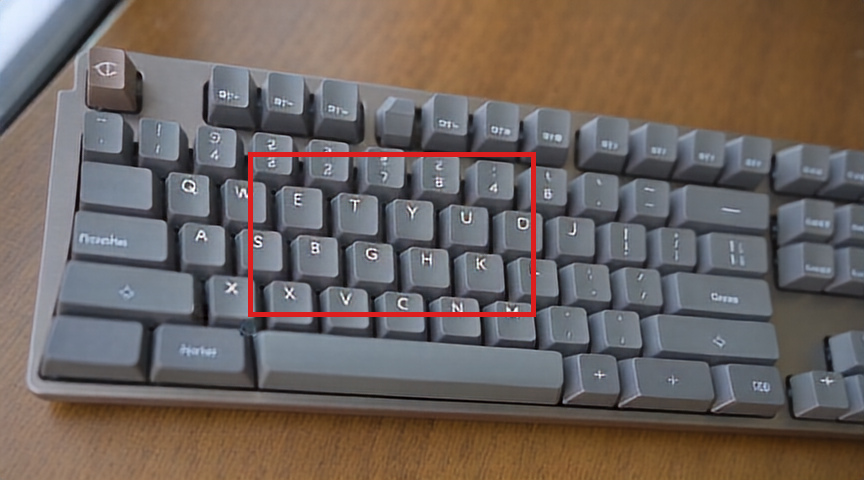} &
\includegraphics[width=0.243\linewidth]{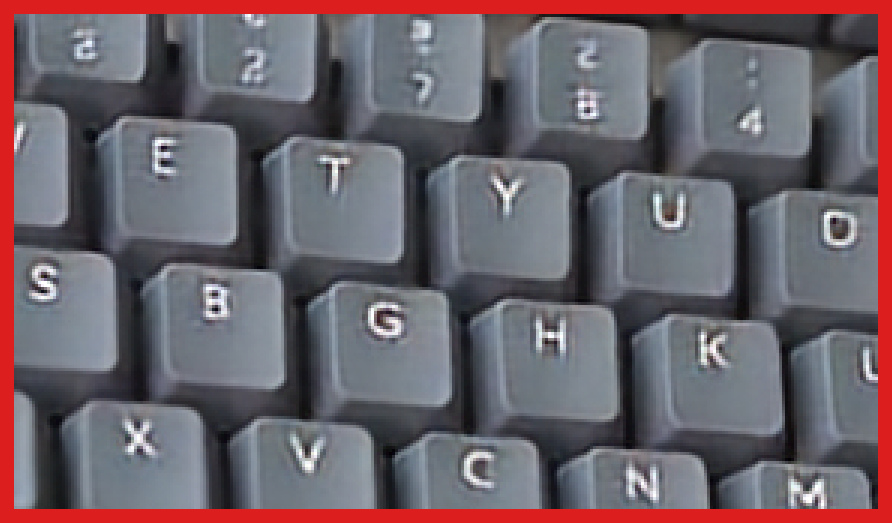}\\[4pt]
\multicolumn{4}{c}{\textit{Chain-link fence}}\\[1pt]
\includegraphics[width=0.243\linewidth]{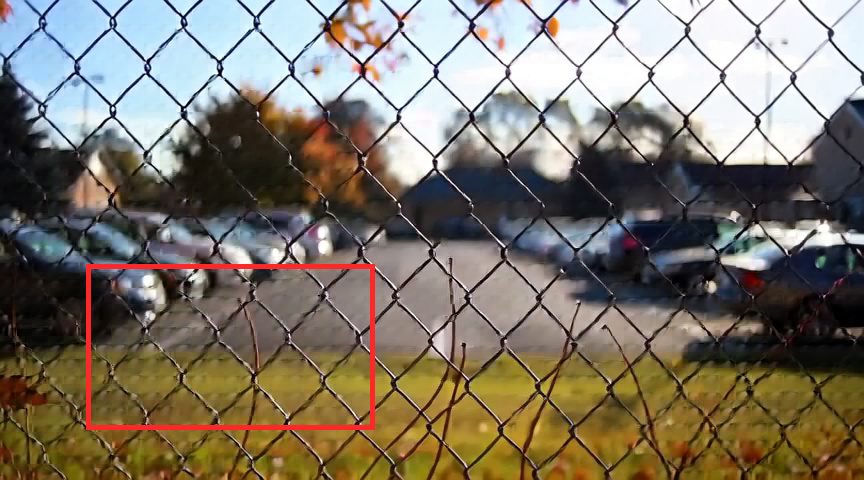} &
\includegraphics[width=0.243\linewidth]{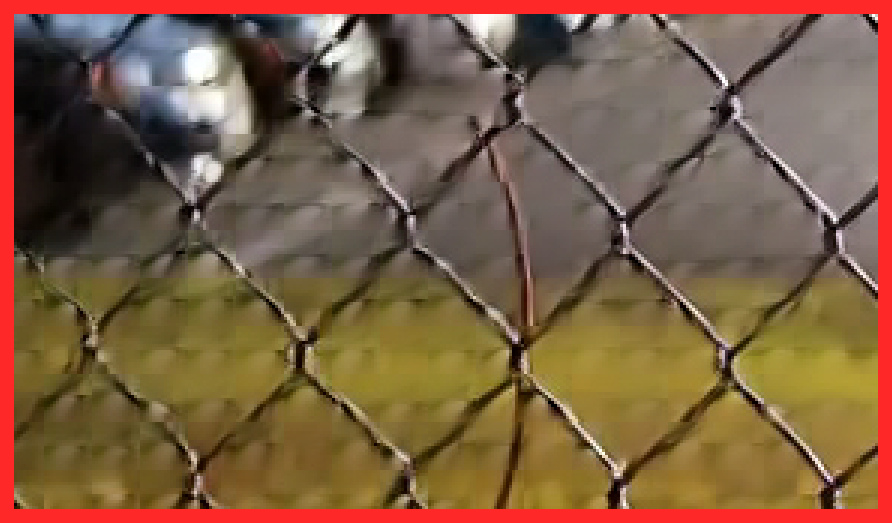} &
\includegraphics[width=0.243\linewidth]{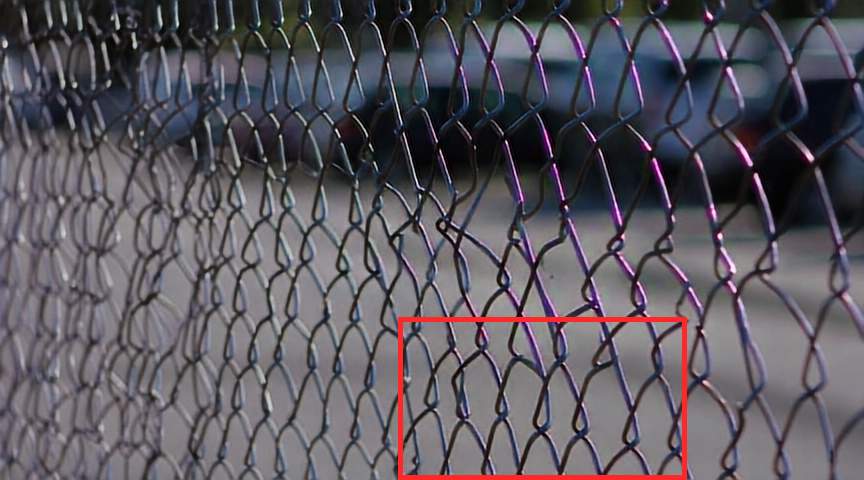} &
\includegraphics[width=0.243\linewidth]{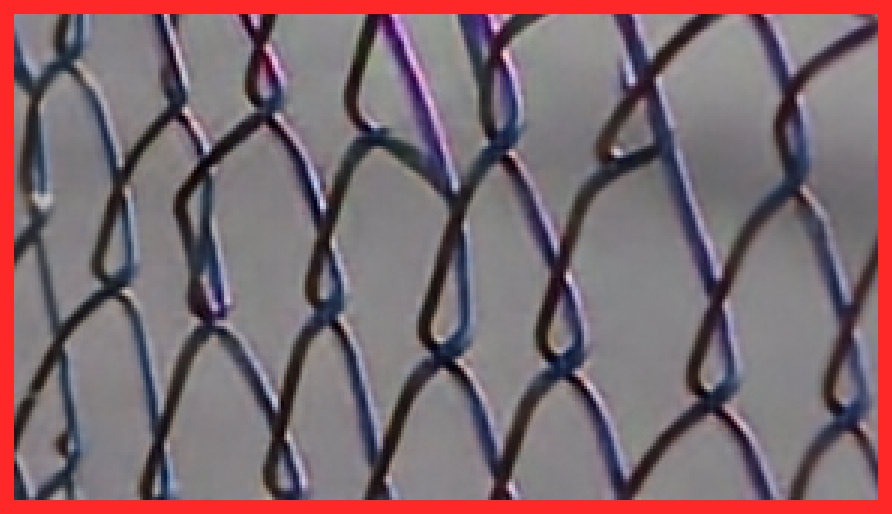}\\[4pt]
\multicolumn{4}{c}{\textit{Printed sheet lifted by hand}}\\[1pt]
\includegraphics[width=0.243\linewidth]{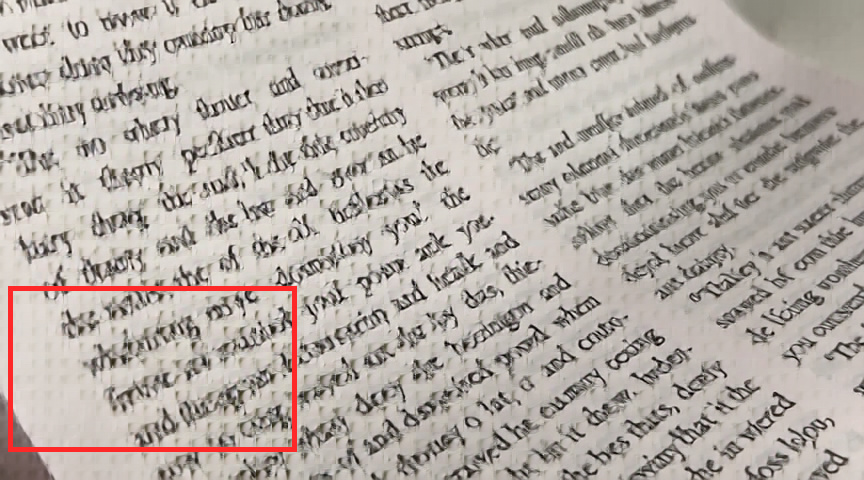} &
\includegraphics[width=0.243\linewidth]{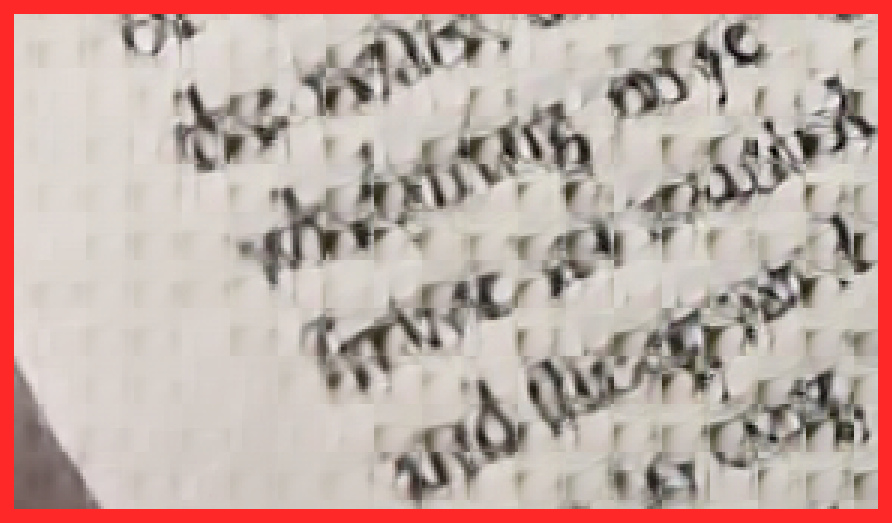} &
\includegraphics[width=0.243\linewidth]{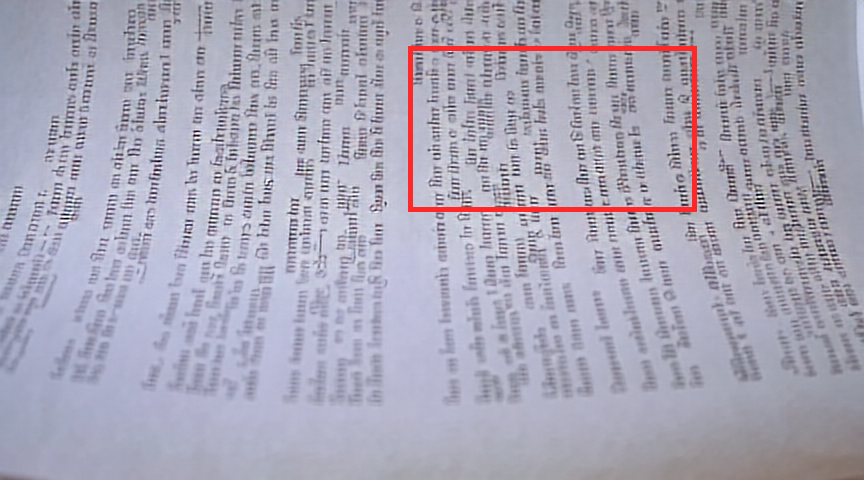} &
\includegraphics[width=0.243\linewidth]{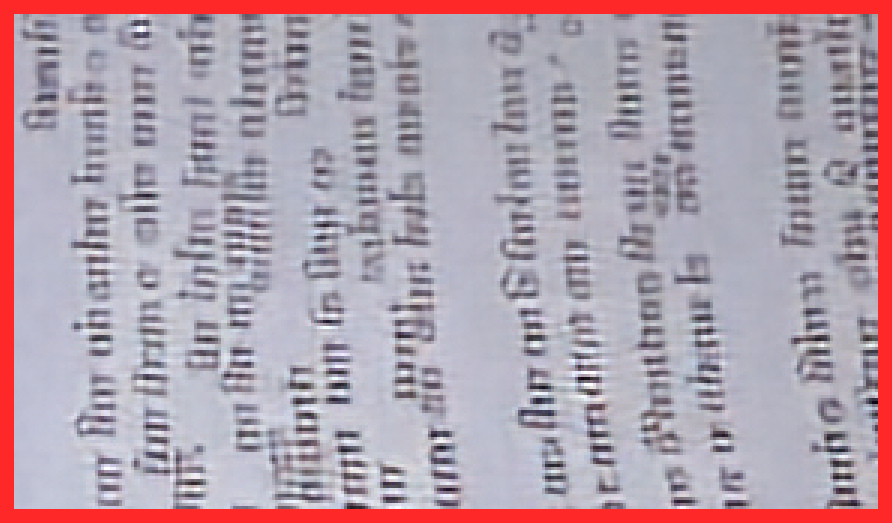}\\
\end{tabular}
\caption{\textbf{Comparison of patch-grid artifacts.}
Frames generated by MiniMax-H3 (left) and our model (right) using identical prompts, with $3{\times}$ magnified crops highlighted by red boxes. MiniMax-H3 exhibits visible grid artifacts in fine textures and structures, including keyboard keys, fences, and printed text. In contrast, our detail head substantially reduces these artifacts, producing smoother patch transitions while preserving fine details.}
\label{fig:supp_blockqual}
\end{figure*}

As shown in Fig.~\ref{fig:supp_blockqual}, similar artifacts also appear in the released MiniMax-H3 model, indicating that they are not unique to pixel-space generation. This is because the MiniMax-H3 VAE decoder also uses a linear projection to reconstruct $16{\times}16$ pixel patches. These artifacts are particularly noticeable in fine structures and repetitive textures, such as keyboard keys, fences, and printed text. In contrast, our proposed detail head substantially reduces these artifacts, producing more continuous structures across patch boundaries.

\subsection{Hierarchical Detail Head}

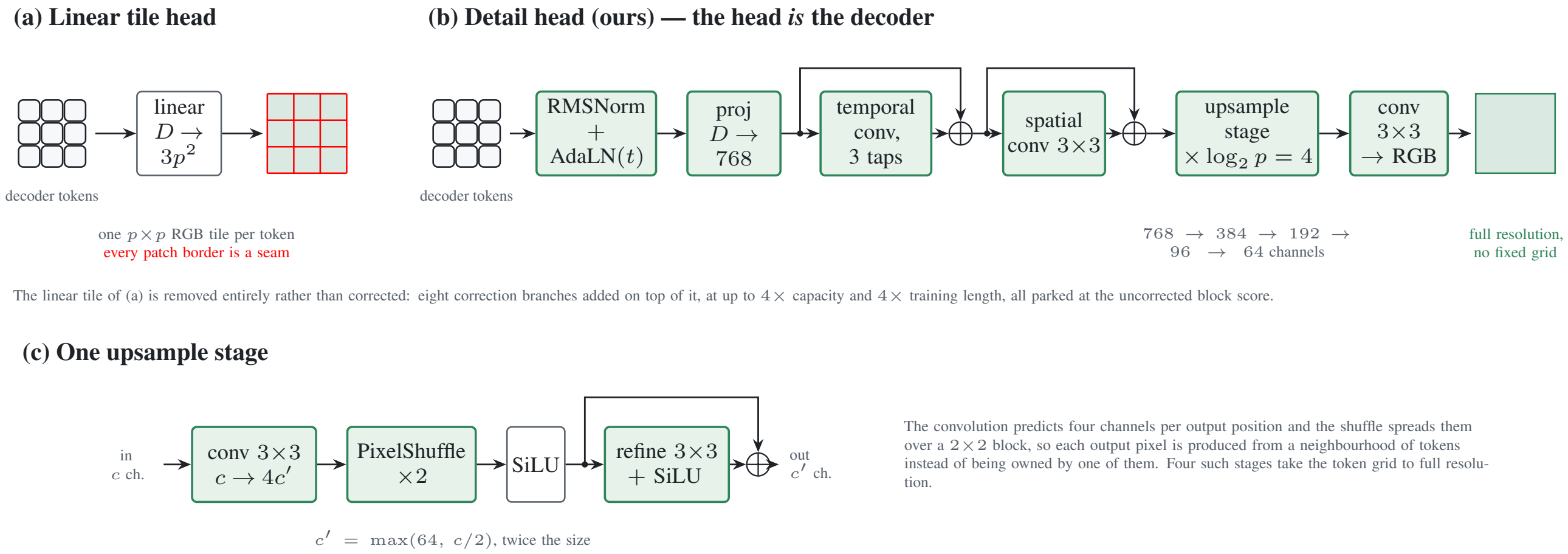
\begin{figure*}[t]
\centering
\resizebox{\linewidth}{!}{\input{figures/system/fig_detailhead}}
\caption{\textbf{The detail head.} \textbf{(a)}~The original output head independently projects each
decoder token into a $p{\times}p$ RGB patch, which can introduce
discontinuities at patch boundaries.
\textbf{(b)}~Our detail head replaces this projection with a
hierarchical convolutional decoder. It uses zero-initialized AdaLN
for timestep conditioning, temporal and spatial convolutions for
feature mixing, and $\log_2 p$ stages of convolution and pixel
shuffle to progressively reconstruct full-resolution pixels.
\textbf{(c)}~Each upsampling stage uses pixel shuffle for
$2{\times}$ spatial upsampling, followed by residual refinement.}
\label{fig:supp_detailhead_arch}
\end{figure*}

Motivated from \cite{wei2026pixelumm}, we replace the linear patch-wise projection with a hierarchical pixel-shuffle head, as illustrated in Fig.~\ref{fig:supp_detailhead_arch}. The head first applies temporal convolution to exchange information across neighboring frames, followed by $\log_2 p$ stages of convolution and pixel shuffle to progressively reconstruct full-resolution pixels. We further fine-tune the model with the detail head for 5k iterations, which effectively removes the patch-grid artifacts, as shown in \cref{fig:supp_blockqual}.

\subsection{VBench}
Tab.~\ref{tab:supp_detailhead_vbench} compares the detail-head model with our main model and the latent MiniMax-H3 baseline across all 16 VBench dimensions. The detail-head model achieves a Total score of $85.25$, improving over the main model ($84.78$) and MiniMax-H3 ($84.45$). We observe improvements in color, spatial relationship, scene, and background/subject consistency, with some trade-offs in multiple objects and dynamic degree.

\section{Benchmark Details}
\label{sec:supp_metrics}

This section defines the evaluation metrics used throughout the supplementary material and explains how to interpret them.

\paragraph{VBench.}
We follow the official VBench evaluation protocol (v0.1.5), including
per-dimension normalization and aggregation weights. The benchmark
evaluates $16$ dimensions, grouped into Quality (7 dimensions) and
Semantic (9 dimensions). All dimensions have equal weight except
dynamic degree, which is weighted by $0.5$. The overall score is
computed as
\begin{equation}
\text{Total} = \frac{4\,\text{Quality} + \text{Semantic}}{5}.
\label{eq:vbench_total}
\end{equation}
Thus, Quality contributes $80\%$ of the Total score, while Semantic
contributes $20\%$.

\paragraph{UnifiedReward-2.0.}
We use UnifiedReward-2.0~\cite{wang2025unified}, a video evaluation
model based on Qwen3-VL-8B. Following its official protocol, we
uniformly sample $16$ frames per video and evaluate prompt alignment,
physical plausibility, and visual style using the full caption.
Each aspect is rated on a $1$--$5$ scale with greedy decoding.
We assess statistical significance using the paired Wilcoxon
signed-rank test across prompts.

\paragraph{Val.\ loss $\Delta$ (\%).}
In the ~\cref{tab:abl_content}, we report the percentage change in validation loss relative to
the reference model, measured at matched training steps and
averaged over the same step window. Results are reported separately
for each clip length, with negative values indicating lower
validation.

\section{Unified Image and Video Generation}
\label{sec:supp_why_cm}

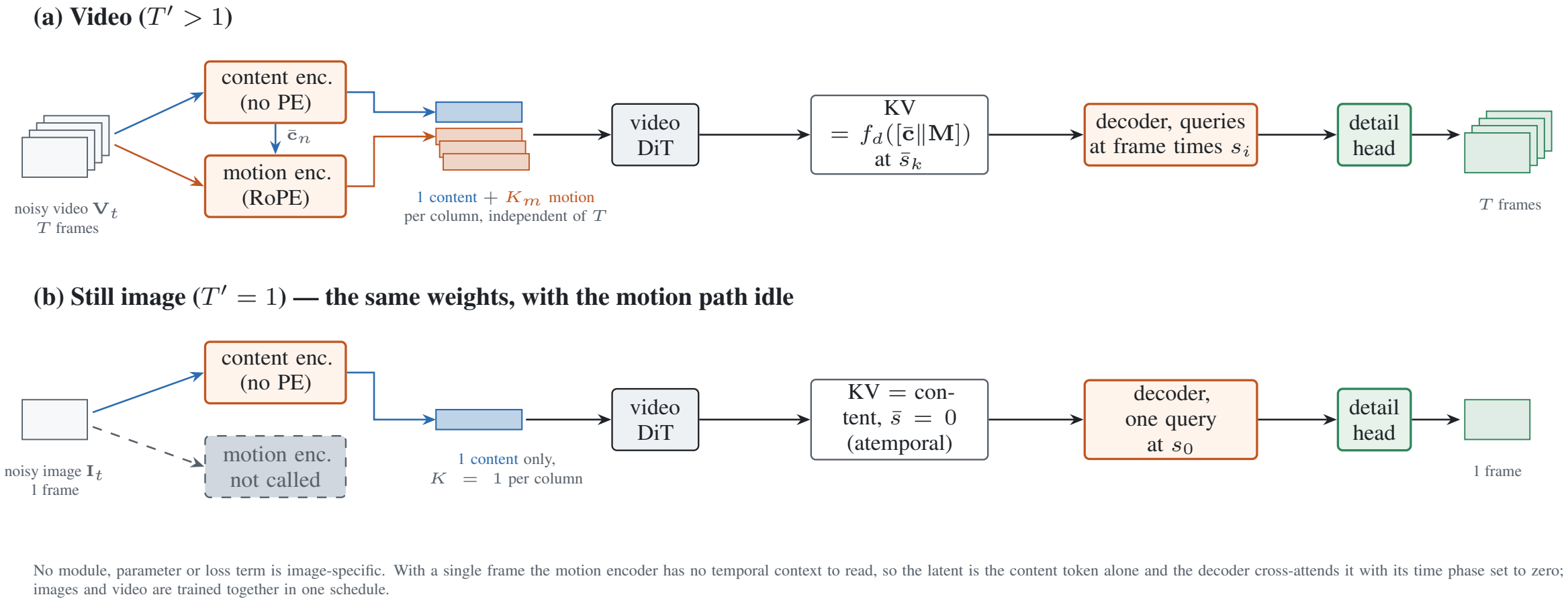
\begin{figure*}[t]
\centering
\resizebox{0.9\linewidth}{!}{\input{figures/system/fig_branch}}
\caption{\textbf{Unified image and video generation.}
\textbf{(a)}~For videos, the encoder produces one content token and
$K_m$ motion tokens per spatial position. The decoder combines these
tokens to reconstruct frames at their corresponding timestamps.
\textbf{(b)}~For images, the motion encoder is bypassed, and the decoder
reconstructs a single frame directly from the content tokens.
Both modalities share the same backbone, Perceiver parameters,
and output head.}
\label{fig:supp_branch}
\end{figure*}

Our model is jointly trained on images and videos using a shared backbone
and Pixel Perceiver. The content--motion representation naturally supports
both modalities. For images ($T=1$), the encoder produces only content
tokens, bypassing the motion encoder. The decoder directly attends to
these content tokens to reconstruct a single frame. For videos, the
encoder additionally produces $K_m$ motion tokens per spatial position
to represent temporal dynamics, as illustrated in
\cref{fig:supp_branch}.

\begin{figure*}[t]
\centering
\includegraphics[width=\linewidth]{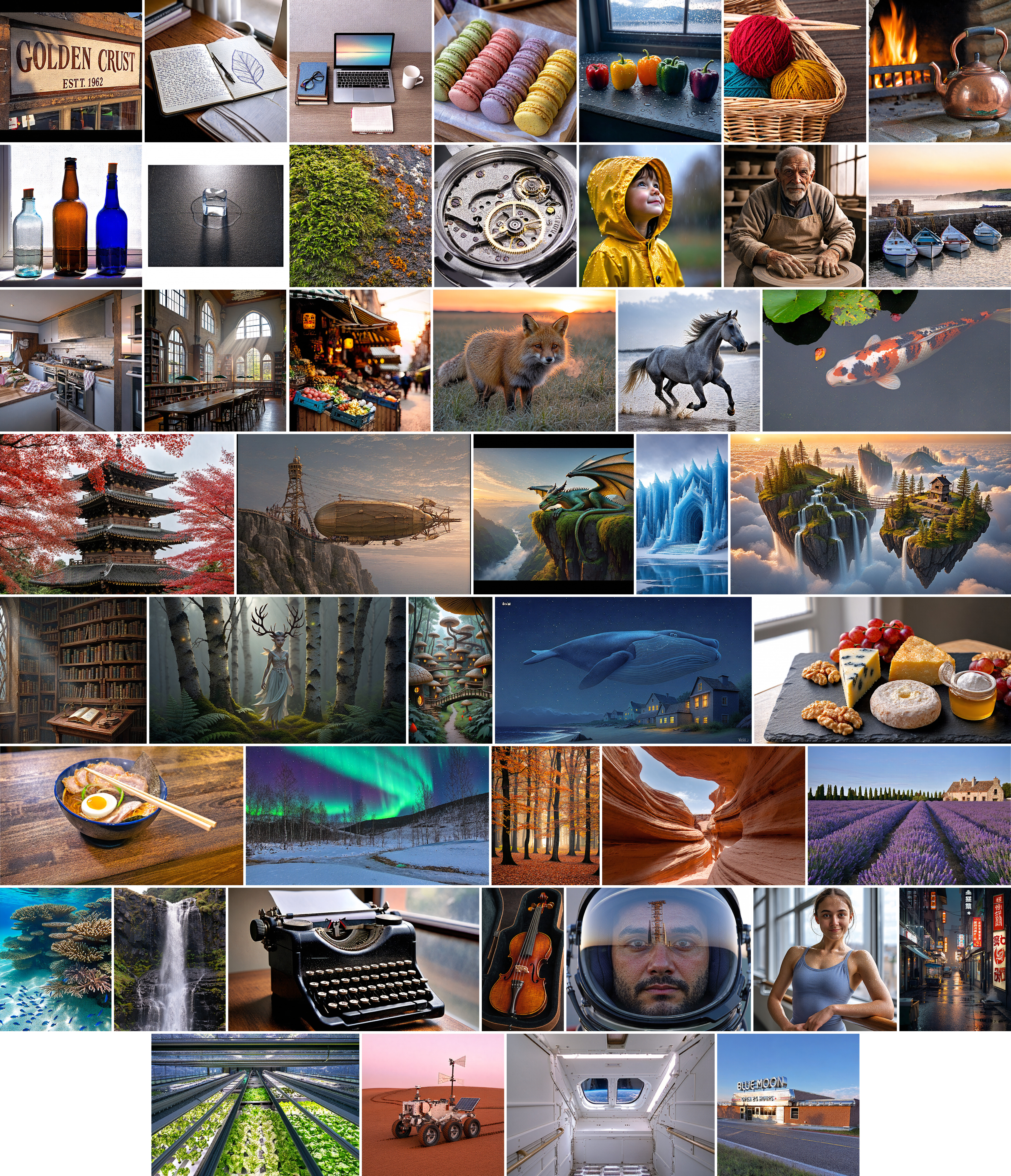}
\caption{\textbf{Text-to-image generation with PPV-H3.}
Generated images at approximately one-megapixel resolution using
CFG $2.5$, demonstrating generation across different aspect ratios,
including square, portrait, and landscape formats.}
\label{fig:img_gallery}
\end{figure*}

Joint training allows the model to learn fine spatial details from
high-resolution images while learning temporal dynamics from videos.
Both modalities share the same backbone, Perceiver parameters, and
output head, without requiring image-specific modules or objectives.
\Cref{fig:img_gallery} presents text-to-image results at different
resolutions and aspect ratios.

\section{Content-Token Ablations}
\label{sec:supp_abl}

This section provides additional results for the content-token designs
compared in Sec.~\ref{sec:ablation}. Evaluation metrics are defined in
Sec.~\ref{sec:supp_metrics}.

\subsection{Content-token designs}
\label{sec:supp_content_design}

We compare three ways to extract the content token: \emph{first frame},
which uses only the first frame; \emph{learned keyframe}, which selects a
frame using straight-through Gumbel-softmax~\cite{jang2016categorical};
and our \emph{soft blend}, which attends to all frames without temporal
positional encoding. All variants share the motion stream, decoder,
token budget, and training configuration, and are evaluated at step 40k.

\begin{figure*}[t]
\centering
\includegraphics[width=\linewidth]{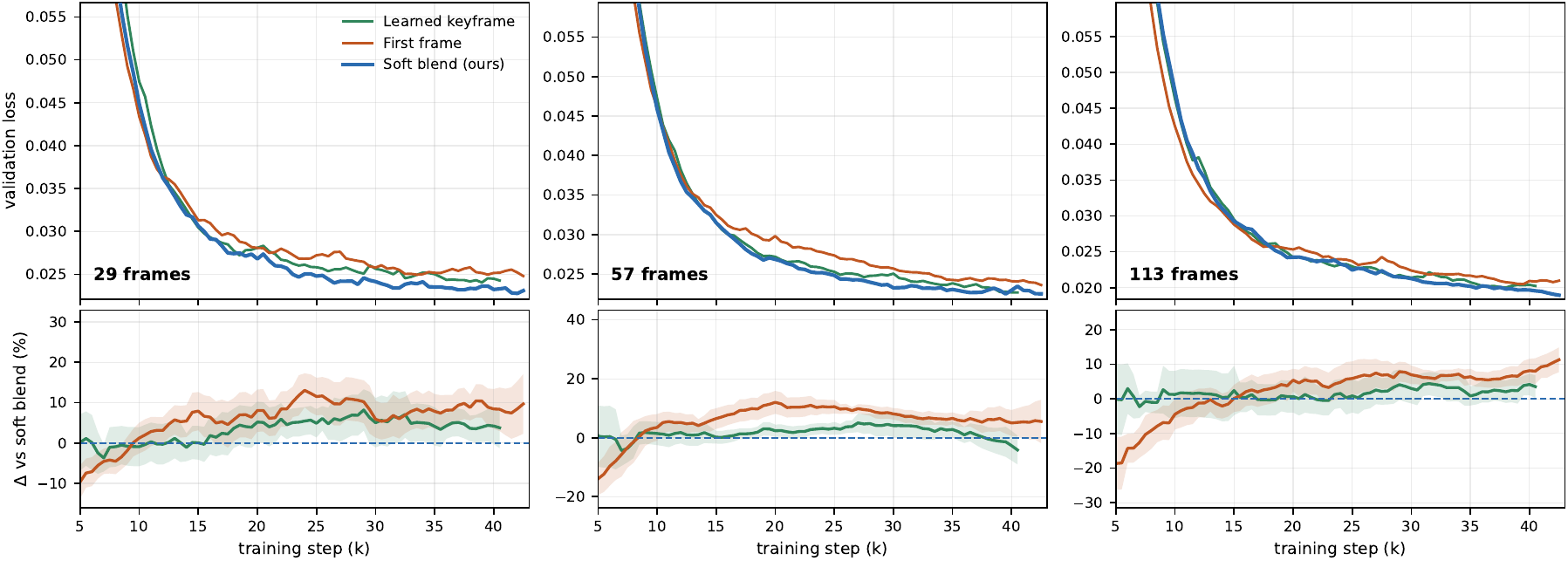}
\caption{\textbf{Validation loss of the content-token variants} (top) and
relative difference from the soft blend.}
    \label{fig:supp_abl_loss}
\end{figure*}

Fig.~\ref{fig:supp_abl_loss} compares validation loss across clip lengths.
The soft blend consistently improves over first-frame content and is
competitive with the learned keyframe. Tab.~\ref{tab:supp_abl_vbench}
reports the full VBench breakdown behind Tab.~\ref{tab:abl_content}.

\begin{table}[t]
\centering
\small
\setlength{\tabcolsep}{4pt}
\begin{tabular}{@{}lccc@{}}
\toprule
VBench (\%) & First frame & Learned keyframe & \textbf{Ours} \\
\midrule
Total & 81.52 & 82.00 & \textbf{82.11} \\
Quality & 81.55 & \textbf{82.24} & 82.18 \\
Semantic & 81.41 & 81.05 & \textbf{81.81} \\
\midrule
Subject consistency & 90.96 & 92.53 & \textbf{92.64} \\
Background consistency & 96.67 & \textbf{96.88} & 96.83 \\
Temporal flickering & \textbf{99.75} & 99.62 & 99.62 \\
Motion smoothness & \textbf{98.12} & 97.92 & 98.06 \\
Dynamic degree & 90.28 & \textbf{94.44} & 91.67 \\
Aesthetic quality & 52.62 & 53.26 & \textbf{53.66} \\
Imaging quality & 53.69 & 54.39 & \textbf{54.41} \\
\midrule
Object class & 96.91 & \textbf{97.94} & 97.71 \\
Multiple objects & 81.63 & \textbf{82.32} & 79.57 \\
Human action & 98.00 & 96.00 & \textbf{99.00} \\
Color & 81.21 & \textbf{86.00} & 82.35 \\
Spatial relationship & 72.73 & 72.04 & \textbf{75.31} \\
Scene & 56.03 & 51.74 & \textbf{56.90} \\
Appearance style & 23.51 & 23.48 & \textbf{23.54} \\
Temporal style & \textbf{26.49} & 26.18 & 26.17 \\
Overall consistency & \textbf{28.75} & 28.43 & 28.71 \\
\bottomrule
\end{tabular}
\caption{\textbf{All 16 VBench dimensions} on the 944 standard prompts (step
40k, shared seeds). Top: aggregates; middle: Quality dimensions; bottom:
Semantic dimensions.}
\label{tab:supp_abl_vbench}
\end{table}

\subsection{Token anatomy and evaluation metrics}
\label{sec:supp_fig3a}
\label{sec:supp_metrics_probes}

We analyze the representations in Fig.~\ref{fig:abl_anatomy} using real
videos noised to $\sigma=0.2$, with the model predicting the clean video
$\mathbf{x}_0$. Let $\mathbf{c}_n$ denote the content token and
$\mathbf{m}_{n,k}$ the $k$th motion token at spatial position $n$.

\paragraph{(a) Motion sensitivity and localization.}
We examine whether motion tokens capture actual changes in the video.
First, we freeze the video by replacing all frames with their temporal
mean and measure the resulting change in motion tokens.
We then compare motion-token energy, computed as the variance across
temporal slots, with pixel motion, measured by the temporal standard
deviation of patch luminance. The high Spearman correlation
($\rho=0.94$) indicates that motion tokens are most active in
regions with actual motion.

\paragraph{(b) Spatial structure in content tokens.}
We visualize the content representations using PCA, projecting
the spatial content tokens onto three principal components as RGB
channels. Similar colors indicate similar features, revealing
how the content tokens group objects and background regions.

\paragraph{(c) Temporal alignment in the decoder.}
We examine whether the decoder attends to motion tokens at the
appropriate times. For each output frame, we identify the motion
slot receiving the highest attention and compare its index with
the frame timestamp. Their high Spearman correlation ($0.997$)
shows that decoder attention closely follows the temporal order
of the motion tokens.

\paragraph{Content change in Tab.~\ref{tab:abl_content}.}
We measure the relative change between token blocks from an edited
clip ($A$) and the original clip ($B$):
\begin{equation}
\Delta(A,B)=\frac{\|A-B\|_F}{\|B\|_F}.
\label{eq:relchange}
\end{equation}
The \emph{shuffle} edit randomly permutes frame order; the \emph{freeze}
edit removes motion by replacing frames with their temporal mean.
A content token that represents persistent appearance should change
little under either edit. Tab.~\ref{tab:abl_content} reports $\Delta$ as a
fraction (e.g., $0.047$); Tab.~\ref{tab:supp_fig3a} reports percentages
($4.7\%$). 

\paragraph{Counterfactual results.}
Tab.~\ref{tab:supp_fig3a} shows that freezing a clip changes our content
tokens by only $4.7\%$, compared with $30.2\%$ for motion tokens.
The content stream also remains nearly unchanged under shuffling
($0.5\%$).
Together, these results indicate that the two streams respond primarily
to different aspects of the input. Fig.~\ref{fig:supp_robustness} shows
the corresponding per-clip measurements.

\begin{table}[t]
\centering
\small
\setlength{\tabcolsep}{4pt}
\begin{tabular}{@{}llccc@{}}
\toprule
Edit & Stream & First frame & Learned kf. & \textbf{Ours} \\
\midrule
Freeze & content $\downarrow$ & 33.4 & 33.2 & \textbf{4.7} \\
Freeze & motion $\uparrow$    & 29.2 & 28.4 & \textbf{30.2} \\
\midrule
Shuffle & content $\downarrow$ & 44.0 & 22.5 & \textbf{0.5} \\
\bottomrule
\end{tabular}
\caption{\textbf{Token changes under counterfactual edits} (\%, mean over 48 real clips). Freeze removes motion and shuffle changes frame order changes appearance. Lower content change under freeze/shuffle and higher motion change under freeze support content--motion separation. Values in Tab.~\ref{tab:abl_content} are fractions rather than percentages.}
\label{tab:supp_fig3a}
\end{table}

\par\medskip\noindent\begin{minipage}{\linewidth}
\centering
\includegraphics[width=\linewidth]{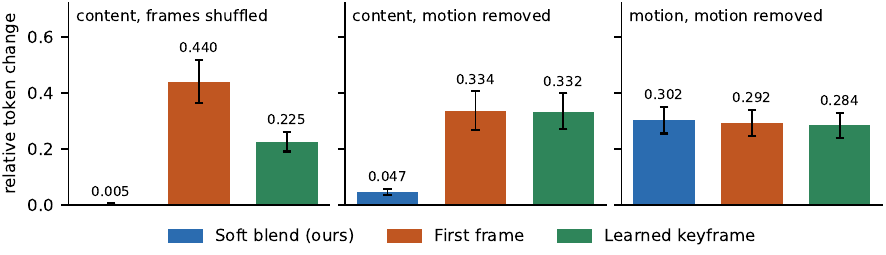}
\captionof{figure}{\textbf{Token changes on 48 real clips} (mean, 95\% CI).}
\label{fig:supp_robustness}
\end{minipage}\par\medskip

\subsection{Additional Analysis and Qualitative Results}
\label{sec:supp_samples}

\begin{figure*}[t]
\centering
\includegraphics[width=0.9\linewidth]{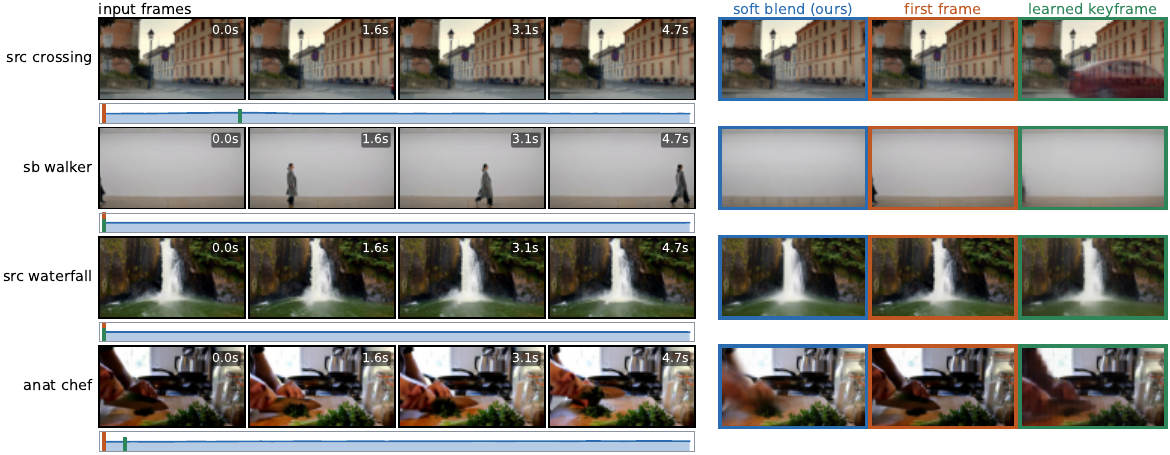}
\caption{\textbf{Content representations across different designs.}
Input frames and their corresponding content-only reconstructions.}
\label{fig:supp_content_choice}
\end{figure*}

\begin{figure*}[t]
\centering
\includegraphics[width=0.9\linewidth]{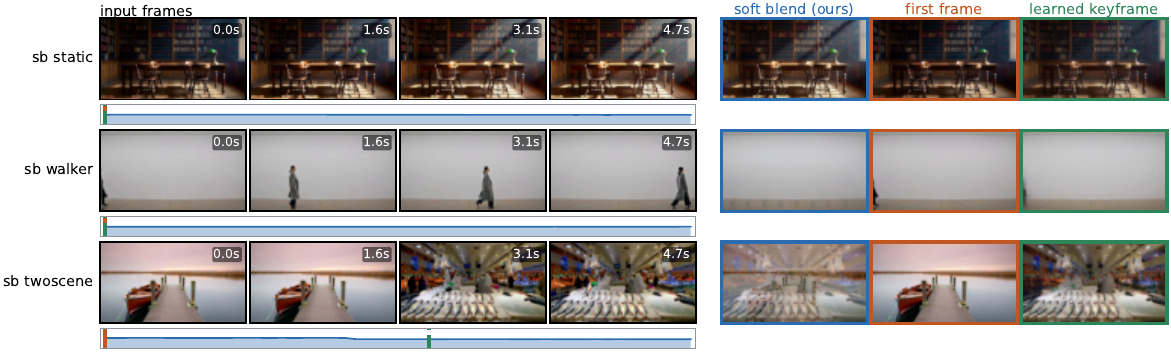}
\caption{\textbf{Content representations across different video types.}
Content-only reconstructions for static, moving, and multi-scene videos.}
\label{fig:supp_softblend_content}
\end{figure*}

\paragraph{Content representation.}
Fig.~\ref{fig:supp_content_choice} compares how different designs
extract content and their content-only reconstructions.
Our soft blend aggregates information across frames rather than
relying on a single frame. As shown in
Fig.~\ref{fig:supp_softblend_content}, the content tokens
preserve static appearance, suppress moving subjects, and
blend scene information in multi-scene videos.

\begin{figure}[t]
\centering
\includegraphics[width=0.9\linewidth]{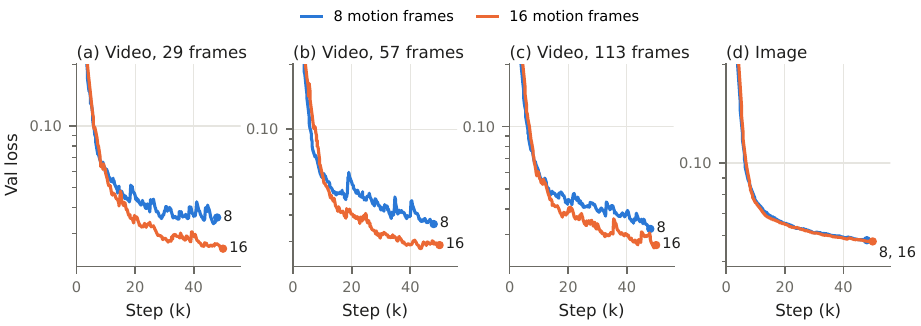}\\[2pt]
\includegraphics[width=0.9\linewidth]{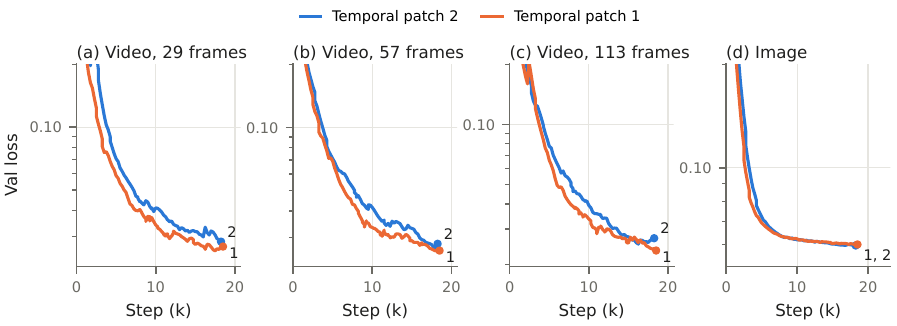}
\caption{\textbf{Tokenizer design ablations.}
Validation loss on 29-, 57-, and 113-frame videos
and images. Top: $K_m=8$ vs.\ $16$ motion tokens.
Bottom: temporal patch size $p_t=1$ vs.\ $2$.}
\label{fig:supp_tokenizer}
\end{figure}

\begin{figure}[t]
\centering
\includegraphics[width=\linewidth]{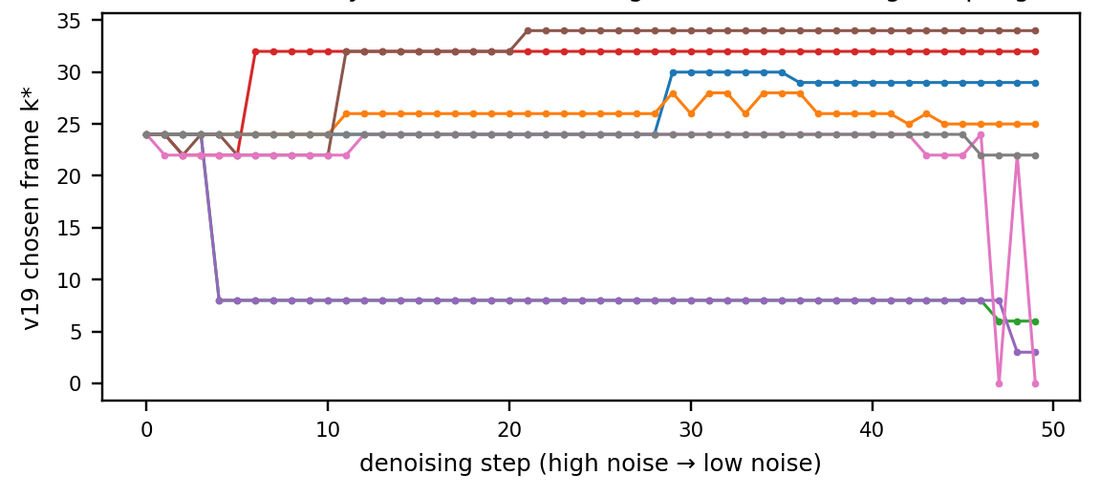}
\caption{\textbf{Learned keyframe selection during denoising.}
Each curve tracks the selected frame across sampling steps
for a different prompt.}
\label{fig:supp_kstar}
\end{figure}

\begin{figure*}[t]
\centering
\includegraphics[width=0.94\linewidth]{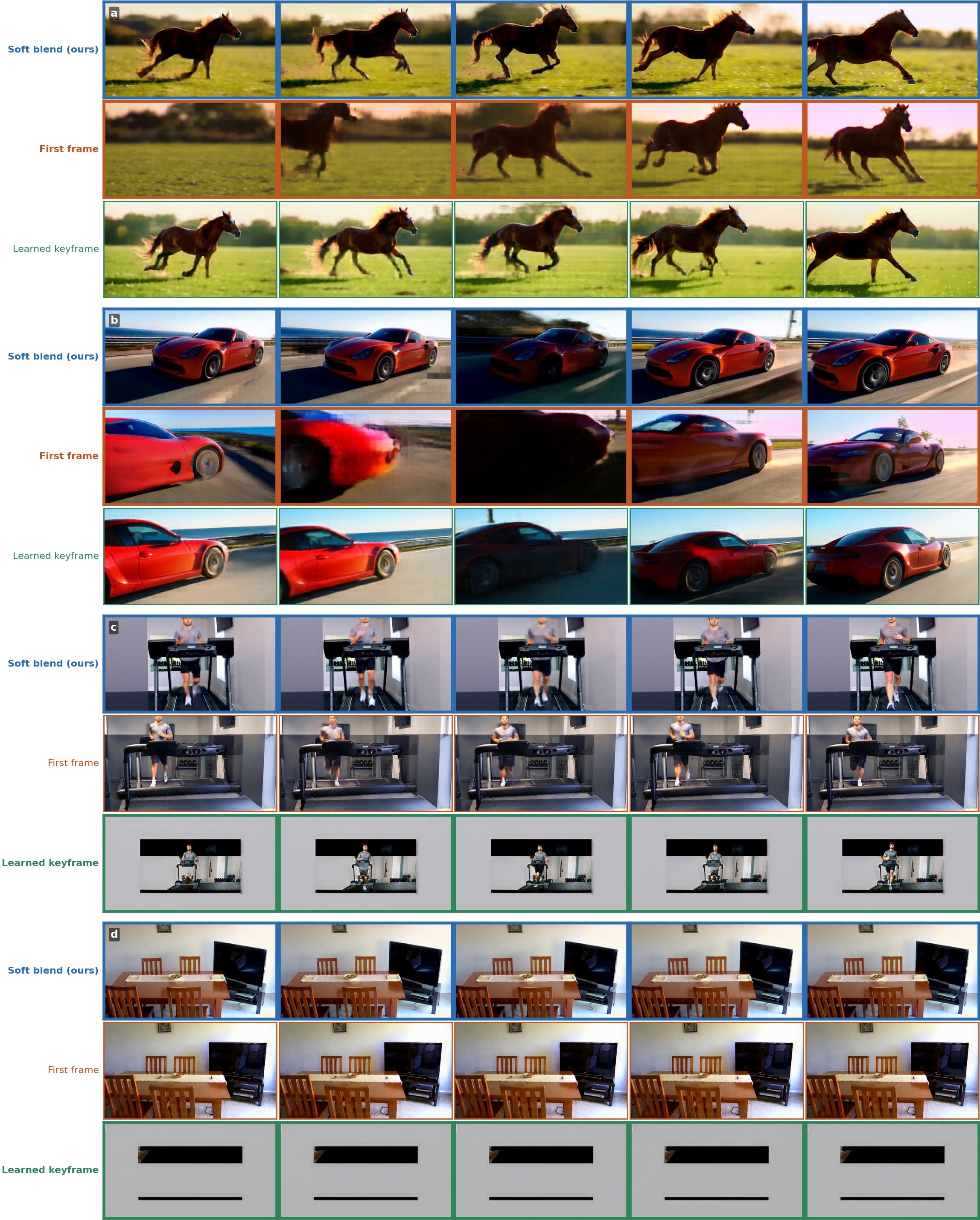}
\caption{\textbf{Failure cases of content-token designs.}
All models use identical prompts, seeds, and sampling settings.
The learned keyframe design fails on the bottom two clips,
while the first-frame design produces severe car distortion
in the second clip.}
\label{fig:supp_abl_failures}
\end{figure*}

\paragraph{Failure cases.}
Fig.~\ref{fig:supp_abl_failures} shows that single-frame
content representations can produce distorted objects or
generation failures. For learned keyframe selection,
Fig.~\ref{fig:supp_kstar} further shows that the selected
frame changes during denoising, leading to an unstable
content representation.

\begin{figure*}[t]
\centering
\includegraphics[width=\linewidth]{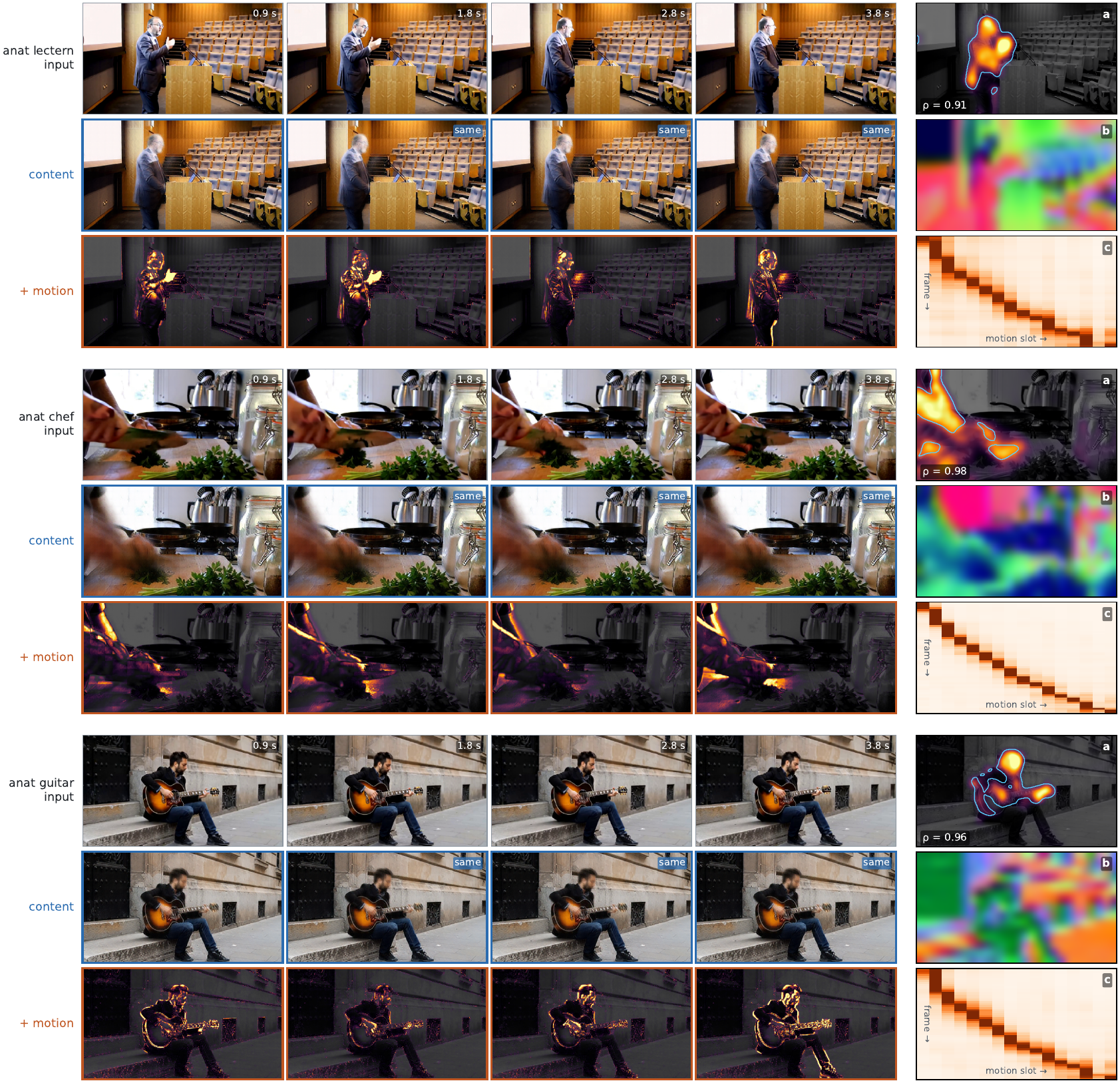}
\caption{\textbf{Additional token-anatomy examples.}
Content tokens preserve static appearance, while motion
tokens capture changing regions (motion localization
$\rho=0.96$ across eight generated clips).}
\label{fig:supp_anatomy}
\end{figure*}

\begin{figure*}[t]
\centering
\includegraphics[width=\linewidth]{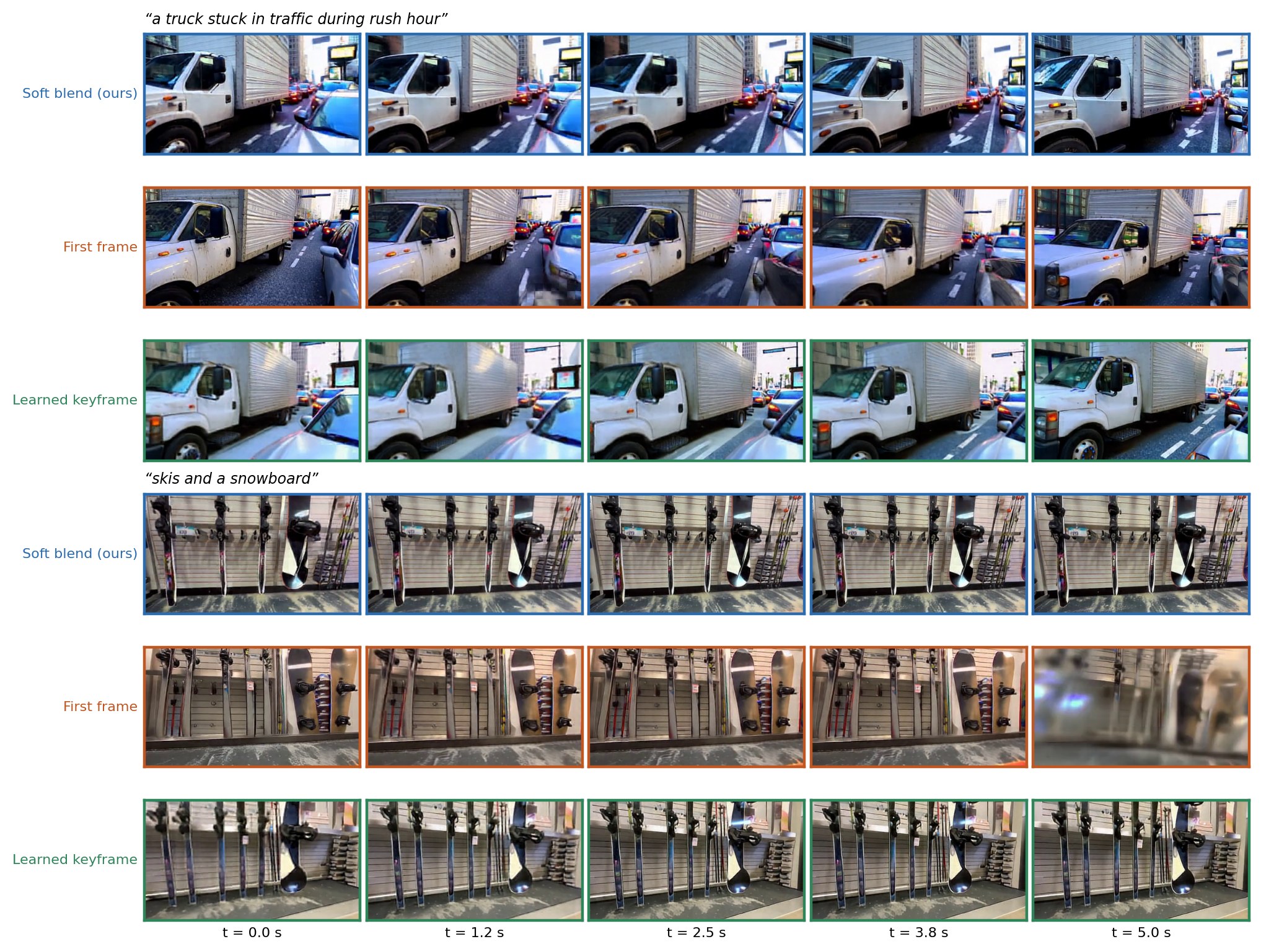}
\caption{\textbf{Additional VBench samples}
comparing different content-token designs.}
\label{fig:supp_samples}
\end{figure*}

\paragraph{Additional ablations.}
Fig.~\ref{fig:supp_anatomy} extends the token-anatomy analysis
to additional clips, showing that content tokens capture
static scene information while motion tokens respond to
temporal changes. Fig.~\ref{fig:supp_tokenizer} reports
validation loss across different video lengths for motion-token
counts and temporal patch sizes. Additional qualitative
comparisons of content-token variants are provided in
Fig.~\ref{fig:supp_samples}.

\section{Variable-Length Video Generation}
\label{sec:supp_length}

The Pixel Perceiver supports variable-length video generation by
compressing any number of frames into a fixed set of content and
motion tokens. This keeps the backbone token count independent of
video length, although the Perceiver's computation still scales
with the number of frames.

\begin{figure*}[p]
\centering
\scriptsize

A storm trooper vacuuming the beach -- 61\,f (5.1\,s)\\[1pt]
\includegraphics[width=0.84\linewidth]{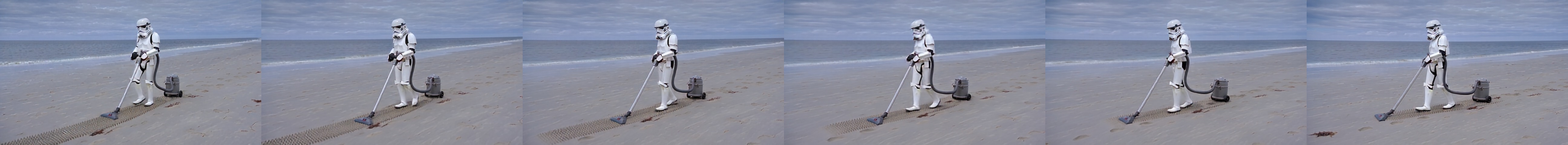}\\[3pt]
85\,f (7.1\,s)\\[1pt]
\includegraphics[width=0.84\linewidth]{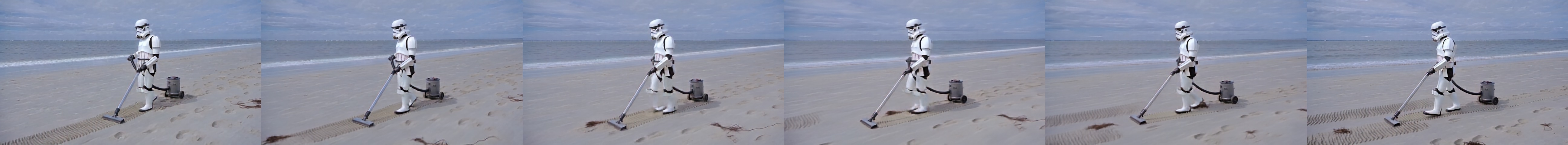}\\[3pt]
97\,f (8.1\,s)\\[1pt]
\includegraphics[width=0.84\linewidth]{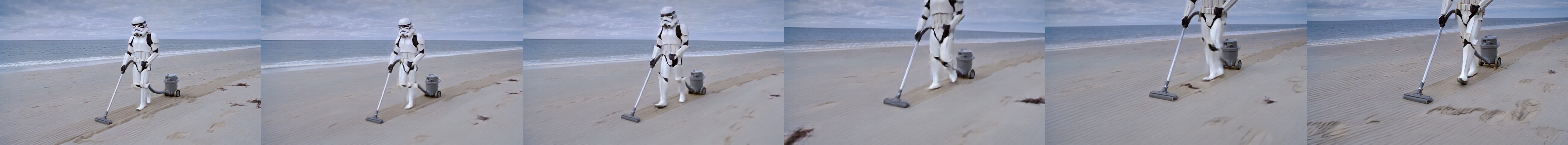}\\[3pt]
124\,f (10.3\,s)\\[1pt]
\includegraphics[width=0.84\linewidth]{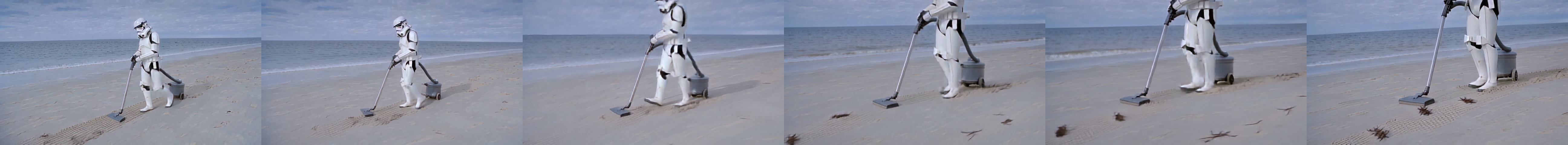}\\[3pt]

A panda standing on a surfboard at sunset -- 61\,f (5.1\,s)\\[1pt]
\includegraphics[width=0.84\linewidth]{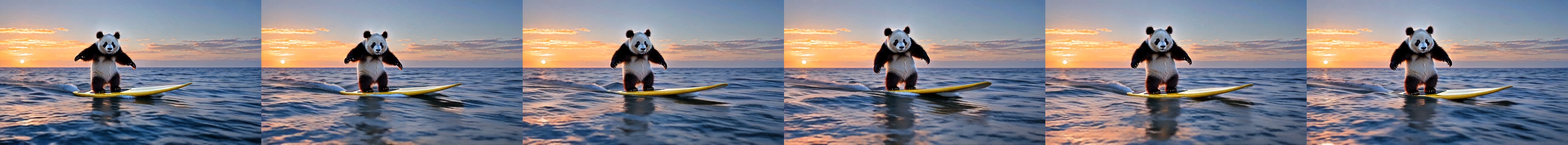}\\[3pt]
85\,f (7.1\,s)\\[1pt]
\includegraphics[width=0.84\linewidth]{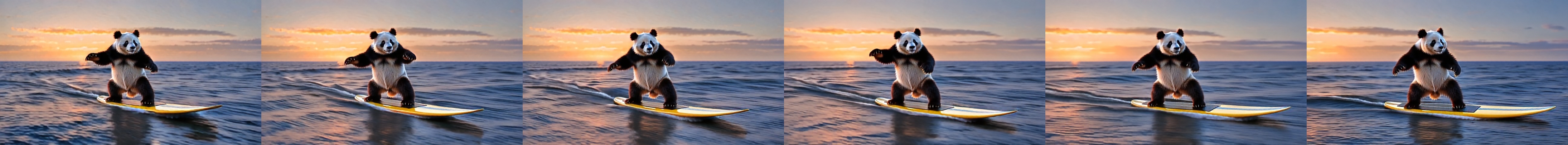}\\[3pt]
97\,f (8.1\,s)\\[1pt]
\includegraphics[width=0.84\linewidth]{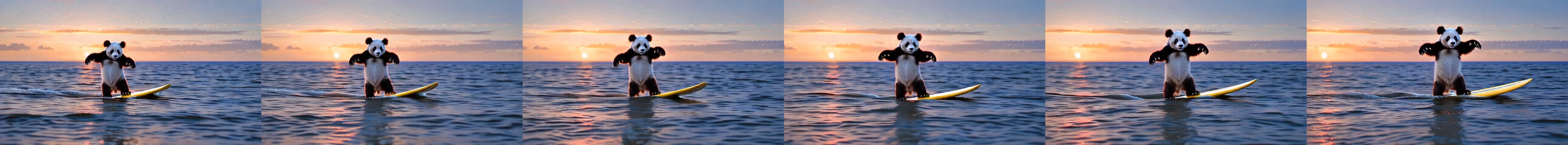}\\[3pt]
124\,f (10.3\,s)\\[1pt]
\includegraphics[width=0.84\linewidth]{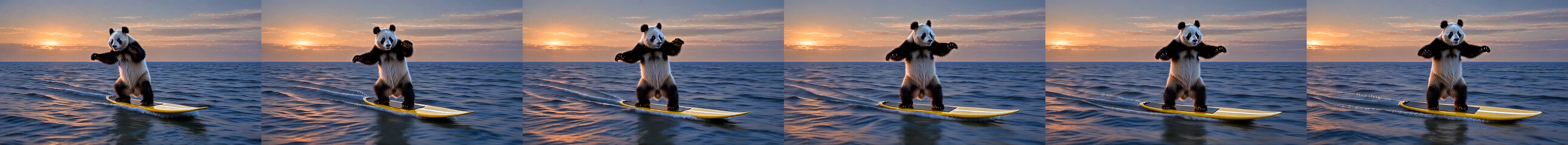}\\[3pt]

Two pandas discussing an academic paper -- 37\,f (3.1\,s)\\[1pt]
\includegraphics[width=0.84\linewidth]{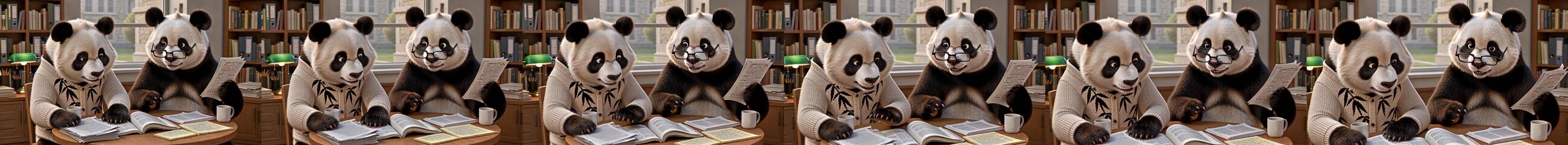}\\[3pt]
61\,f (5.1\,s)\\[1pt]
\includegraphics[width=0.84\linewidth]{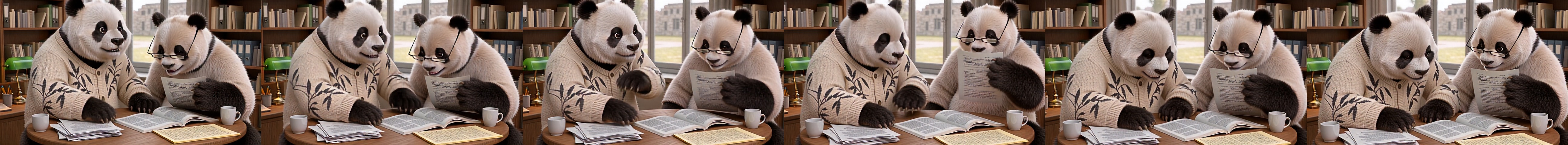}\\[3pt]
85\,f (7.1\,s)\\[1pt]
\includegraphics[width=0.84\linewidth]{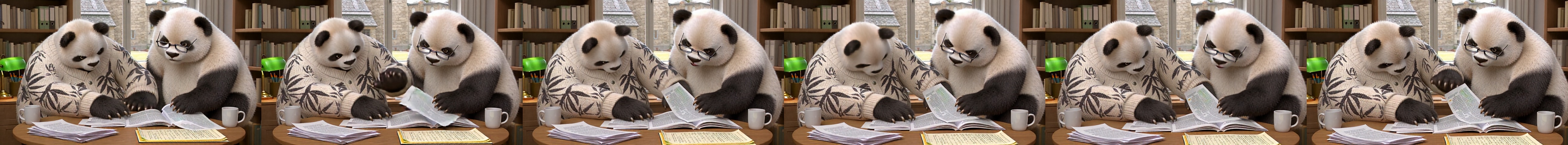}\\[3pt]
97\,f (8.1\,s)\\[1pt]
\includegraphics[width=0.84\linewidth]{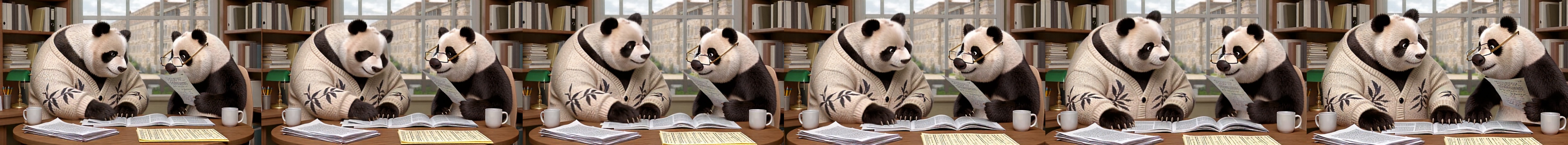}\\[3pt]

\caption{\textbf{Variable-length video generation.}
Three prompts generated at four different lengths each,
ranging from 37 to 124 frames at 12 fps.
Six evenly spaced frames are shown per video.}
\label{fig:supp_len_ladder}
\end{figure*}

Fig.~\ref{fig:supp_len_ladder} shows generated videos ranging from
37 to 124 frames (3.1--10.3 seconds) at 12 fps. All videos are
generated using the same model and sampling settings, varying only
the requested number of frames. Across these examples, the model
maintains consistent subject appearance and scene composition
at different lengths.

\section{Fast Motion and Multi-Scene Generation}
\label{sec:supp_motion_scene}

We further evaluate the model on fast motion and multi-scene generation,
which require capturing complex temporal changes with a fixed token budget.
All videos are generated at $864{\times}480$ resolution with $124$ frames
at $12$ fps, using CFG $3$, shift $18$, and $35$ Euler steps.

\begin{figure*}[p]
\centering
\scriptsize

\textbf{Fast motion}\\[2pt]
cheetah\\[1pt]
\includegraphics[width=0.92\linewidth]{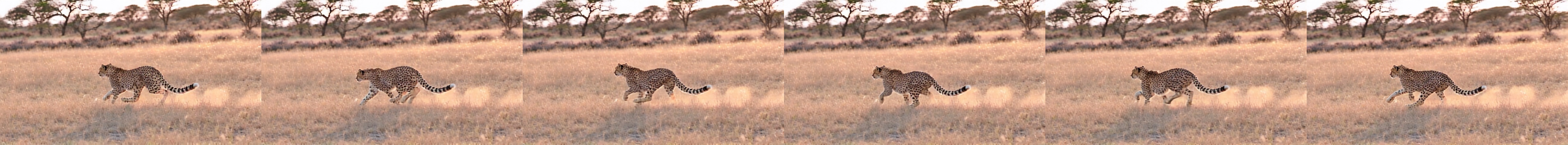}\\[3pt]
motorcycle\\[1pt]
\includegraphics[width=0.92\linewidth]{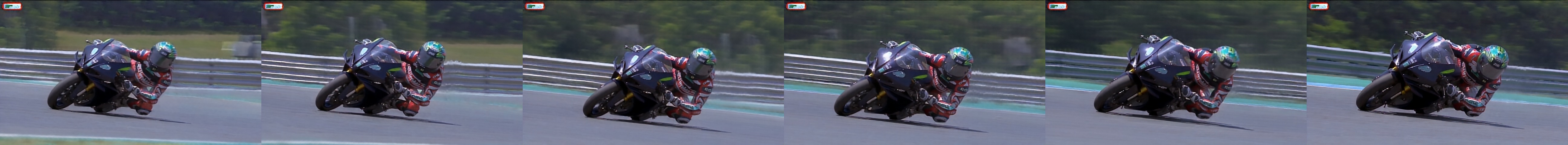}\\[3pt]
speedboat\\[1pt]
\includegraphics[width=0.92\linewidth]{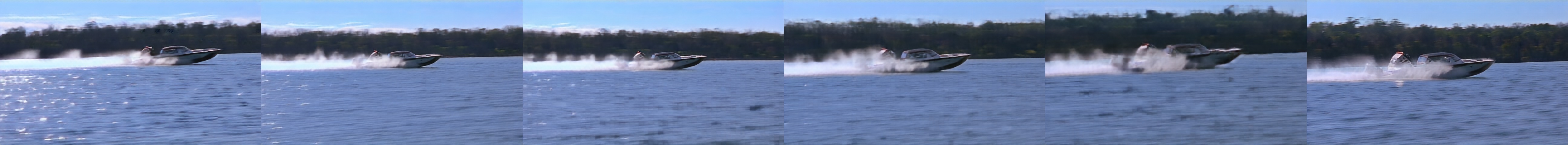}\\[3pt]
skateboarder\\[1pt]
\includegraphics[width=0.92\linewidth]{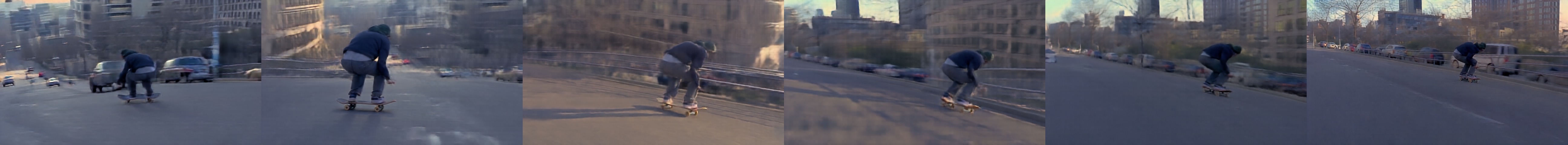}\\[3pt]
drifting car\\[1pt]
\includegraphics[width=0.92\linewidth]{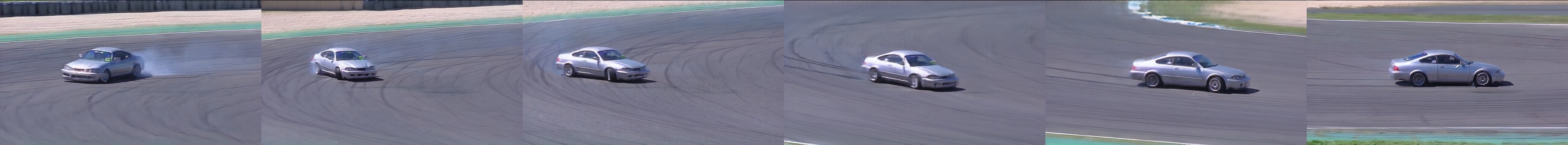}\\[3pt]
runner\\[1pt]
\includegraphics[width=0.92\linewidth]{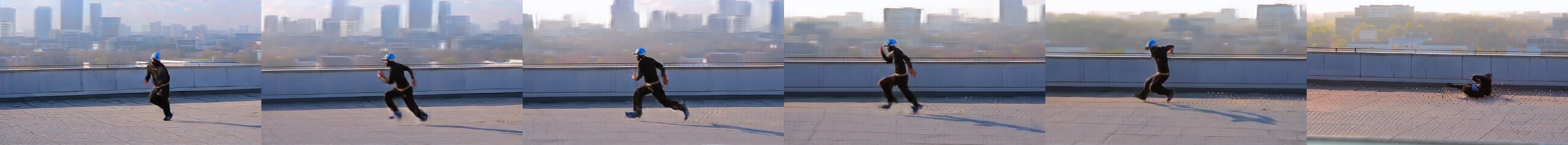}\\[3pt]

\smallskip
\textbf{Multi-scene generation}\\[2pt]
cut: photo studio $\rightarrow$ slot canyon\\[1pt]
\includegraphics[width=0.92\linewidth]{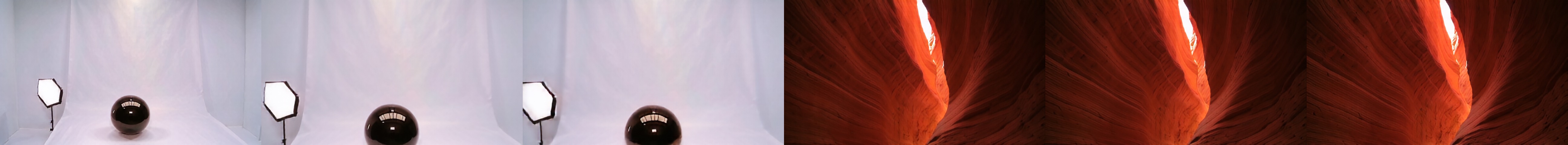}\\[3pt]
cut: kitchen $\rightarrow$ neon street\\[1pt]
\includegraphics[width=0.92\linewidth]{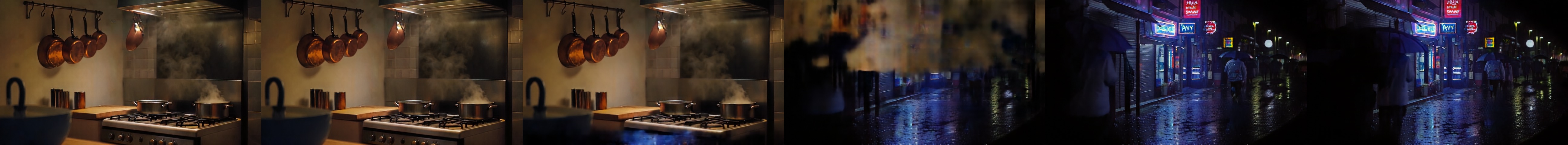}\\[3pt]
cut: rain-soaked road $\rightarrow$ desert highway\\[1pt]
\includegraphics[width=0.92\linewidth]{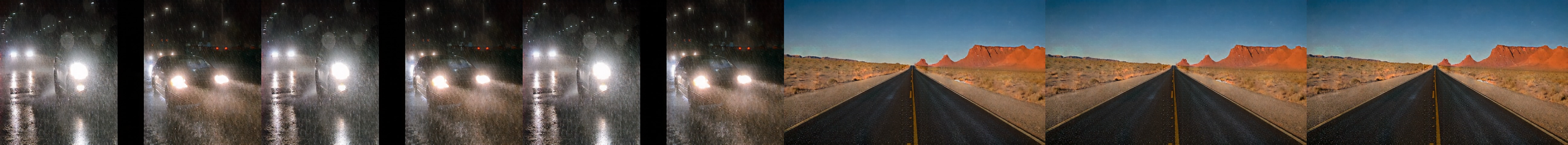}\\[3pt]
slide: brick hall $\rightarrow$ bamboo forest\\[1pt]
\includegraphics[width=0.92\linewidth]{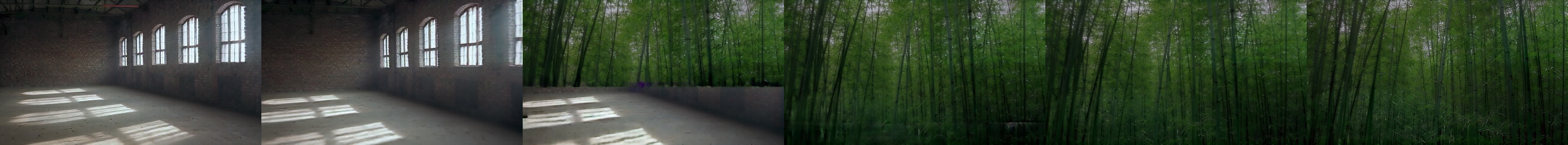}\\[3pt]
slide: snow forest $\rightarrow$ spice market\\[1pt]
\includegraphics[width=0.92\linewidth]{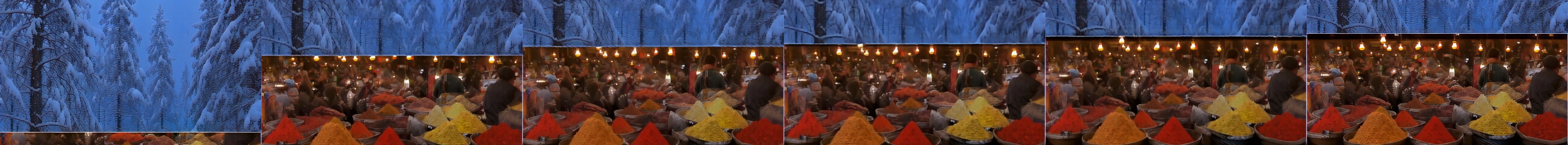}\\[3pt]

\caption{\textbf{Fast-motion and multi-scene generation.}
All videos contain $124$ frames at $12$ fps.
Top: examples of fast-moving subjects with consistent appearance
and structure. Bottom: multi-scene videos showing abrupt cuts
and sliding transitions between distinct scenes.}
\label{fig:supp_motionscene}
\end{figure*}

\paragraph{Fast motion.}
We evaluate $24$ prompts involving fast-moving subjects, including
animals, vehicles, and athletes. Fig.~\ref{fig:supp_motionscene} (top)
shows examples where the model maintains coherent subject appearance
and structure throughout rapid motion.

\paragraph{Multi-scene generation.}
We evaluate $12$ prompts describing two distinct scenes within a
single video. As shown in Fig.~\ref{fig:supp_motionscene} (bottom),
the model generates both abrupt scene cuts and smooth sliding
transitions while preserving the appearance of each scene.
These results demonstrate the flexibility of the time-anchored
motion representation in handling different temporal structures.

\section{Sample Gallery}
\label{sec:supp_gallery}
\begin{figure*}[p]
\centering
\scriptsize
a horse and a sheep\\[1pt]%
  \includegraphics[width=0.83\linewidth]{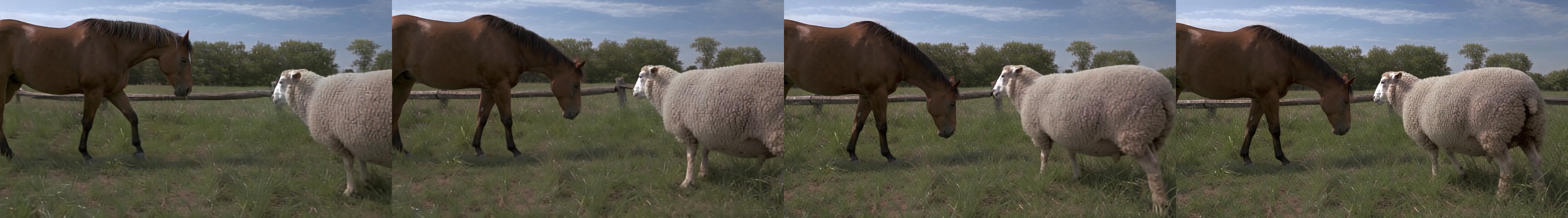}\\[3pt]
a person is roller skating\\[1pt]%
  \includegraphics[width=0.83\linewidth]{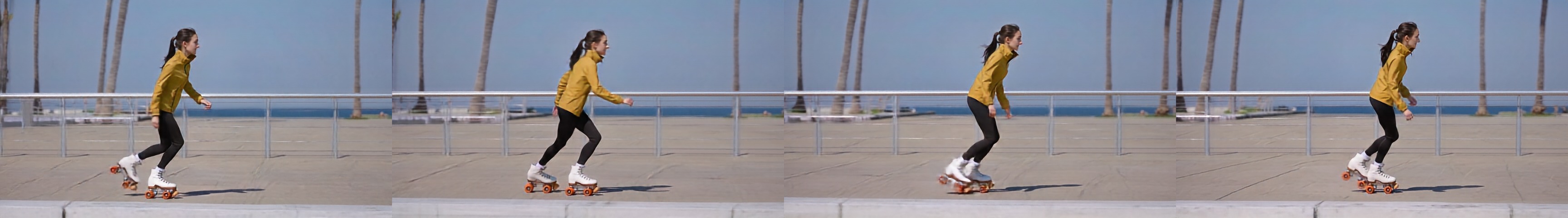}\\[3pt]
a person swimming in ocean\\[1pt]%
  \includegraphics[width=0.83\linewidth]{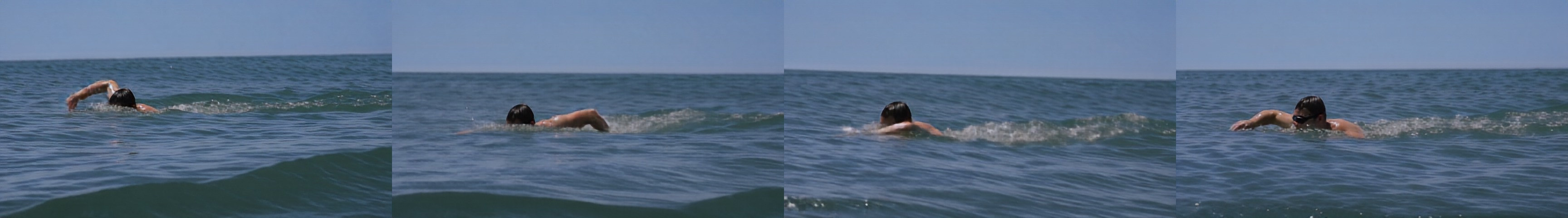}\\[3pt]
a person eating a burger\\[1pt]%
  \includegraphics[width=0.83\linewidth]{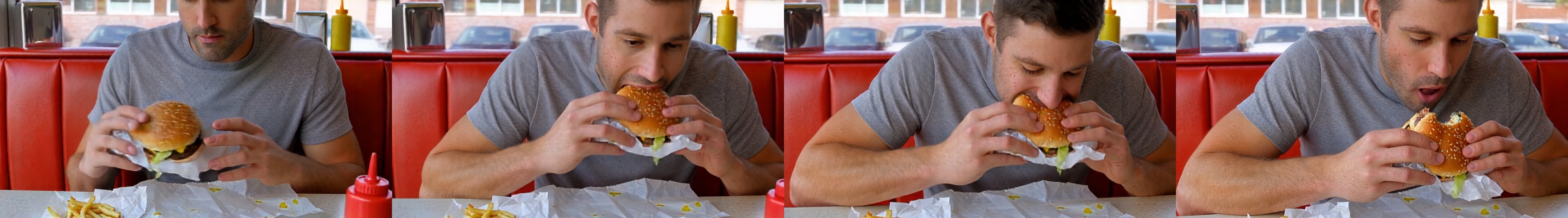}\\[3pt]
a beautiful coastal beach in spring, waves lapping on sand, Van Gogh style\\[1pt]%
  \includegraphics[width=0.83\linewidth]{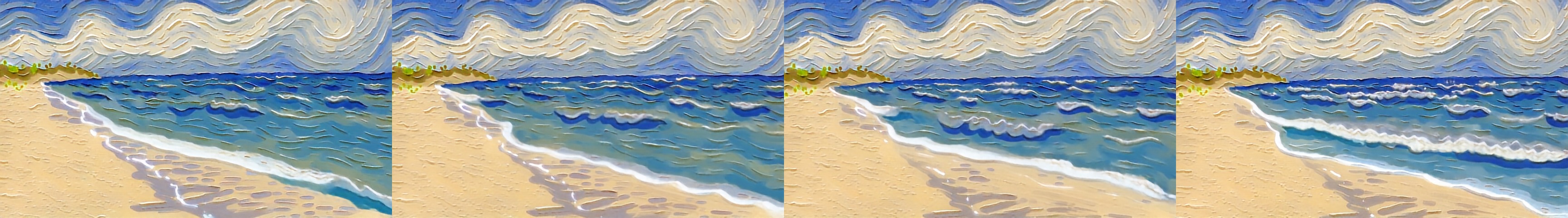}\\[3pt]
a turtle swimming in ocean\\[1pt]%
  \includegraphics[width=0.83\linewidth]{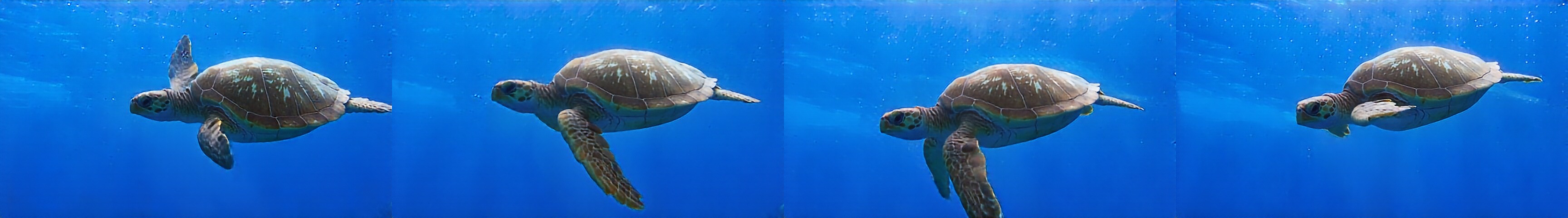}\\[3pt]
two pandas discussing an academic paper\\[1pt]%
  \includegraphics[width=0.83\linewidth]{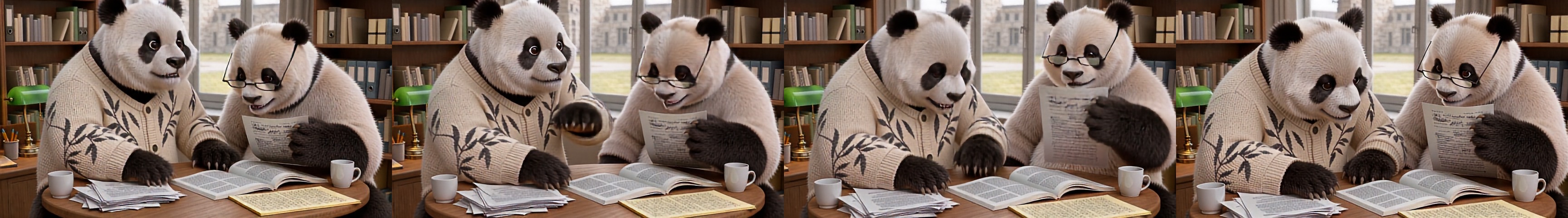}\\[3pt]
an astronaut flying in space\\[1pt]%
  \includegraphics[width=0.83\linewidth]{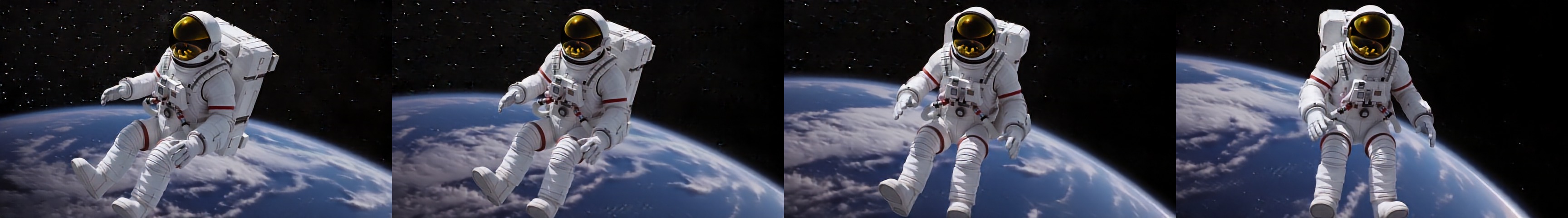}\\[3pt]
a red car\\[1pt]%
  \includegraphics[width=0.83\linewidth]{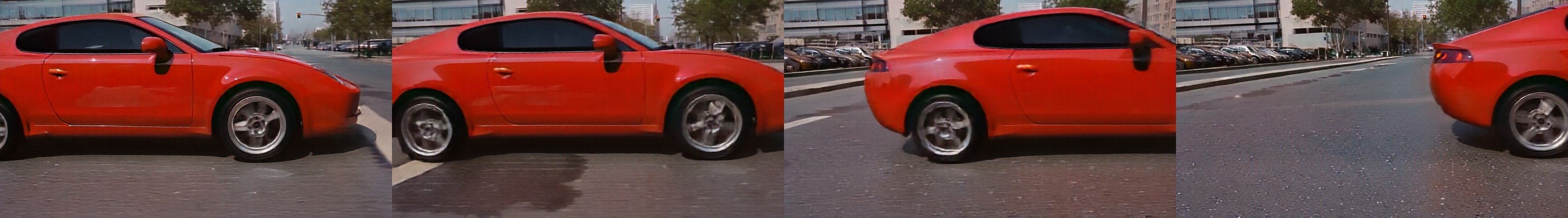}\\[3pt]
\caption{\textbf{VBench samples from PPV-H3.} Nine prompts, four frames
spanning each clip, left to right; checkpoint 5200 at $864{\times}480$, 61
frames at 12\,fps, CFG 3 / shift 18.}
\label{fig:vbench_samples}
\end{figure*}

Fig.~\ref{fig:vbench_samples} shows samples of PPV-H3 across a range of VBench
prompts.

\section{Temporal Patchify Instead of a Perceiver}
\label{sec:supp_patchify}
A simpler way to cut the token count is to patchify along time as well as space: replace the
Perceiver with a $4{\times}16{\times}16$ patch embedding, so four frames collapse into one token
row and the sequence shrinks by the same factor as ours. We tried this on the base model, starting
from the same pretrained latent checkpoint and following the same conversion recipe.

\begin{figure}[t]
\centering
\scriptsize
\setlength{\tabcolsep}{1.5pt}
\begin{tabular}{@{}cccc@{}}
\includegraphics[width=0.243\linewidth]{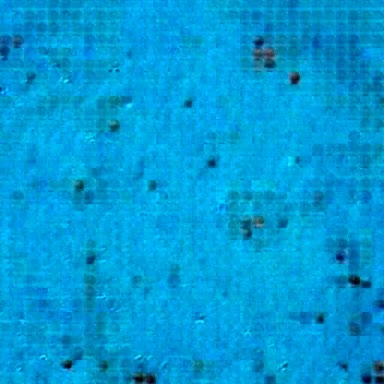} &
\includegraphics[width=0.243\linewidth]{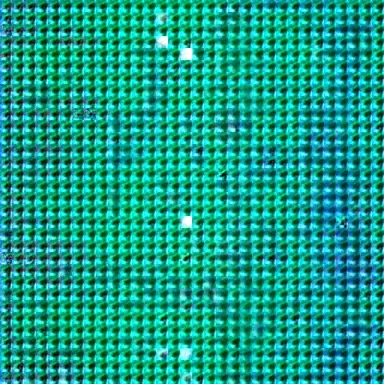} &
\includegraphics[width=0.243\linewidth]{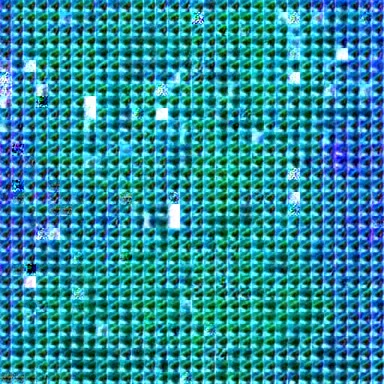} &
\includegraphics[width=0.243\linewidth]{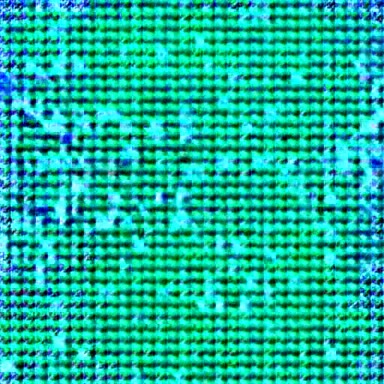}
\end{tabular}
\caption{\textbf{Temporal patchify collapses.} Text-to-video samples at step 10k from the
$4{\times}16{\times}16$ patch-embedding variant, one frame from each of four different prompts.}
\label{fig:supp_pf4_collapse}
\end{figure}

Fig.~\ref{fig:supp_pf4_collapse} shows text-to-video samples at step 10k: every
prompt returns the same regular lattice of colour, with no scene content at all. Lowering the
learning rate, lengthening the warmup and staging the trainable set did not change the outcome.

\begin{figure}[t]
\centering
\includegraphics[width=0.92\linewidth]{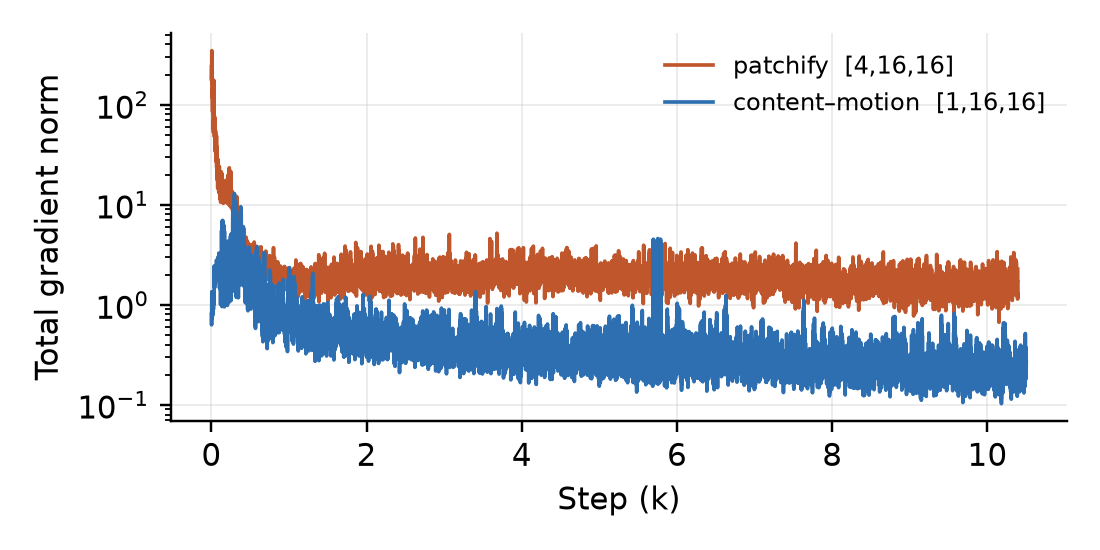}
\caption{\textbf{Gradient norm, temporal patchify vs.\ content--motion}, over the first 10k steps,
log scale. Median $1.87$ against $0.33$ ($5.7\times$); over the last 2k steps, $1.63$ against
$0.24$.}
\label{fig:supp_pf4_gradnorm}
\end{figure}

The instability is visible on the training side as well, independent of any sampling choice.
Fig.~\ref{fig:supp_pf4_gradnorm} compares the gradient norm of the temporally patchified run with
our content--motion model over the first 10k steps, both finetuned from the same latent checkpoint.
The median is $1.87$ against $0.33$, and the separation persists to the end of
the window ($1.63$ against $0.24$ over the last 2k steps). The run never diverges to NaN -- the
weights stay finite and the reconstruction loss falls -- but the generator does not survive it.


\section{Implementation Details}
\label{sec:supp_impl}

Tab.~\ref{tab:supp_hparams} lists the architecture and training settings, and
Tab.~\ref{tab:supp_tokens} the resulting backbone token counts.

\begin{table}[h]
\centering
\small
\setlength{\tabcolsep}{4pt}
\begin{tabular}{@{}lrrr@{}}
\toprule
Clip & Pixel patches & Latent & \textbf{PPV} \\
\midrule
$240{\times}432$, 5\,s at 12\,fps & 24{,}705 & 6{,}480 & 6{,}885 \\
$512{\times}896$, 5\,s at 24\,fps & 216{,}832 & 55{,}552 & 30{,}464 \\
$512{\times}896$, 10\,s at 24\,fps & 431{,}872 & 109{,}312 & 30{,}464 \\
\bottomrule
\end{tabular}
\caption{\textbf{Video tokens per clip} entering the backbone for internal model.}
\label{tab:supp_tokens}
\end{table}

\begin{table}[h]
\centering
\small
\setlength{\tabcolsep}{4pt}
\resizebox{\linewidth}{!}{%
\begin{tabular}{@{}ll@{}}
\toprule
\multicolumn{2}{@{}l}{\emph{Pixel Perceiver}} \\
Patch size $p$ / motion tokens $K_m$ & 16 / 16 \\
Width $D$ / heads & 2048 / 16 \\
Encoder layers $L_e$ (content, motion) & 4 \\
Temporal encoder layers $L_t$ & 4 \\
Decoder layers $L_d$ & 4 \\
Block & pre-norm, RMSNorm, SwiGLU \\
Parameters & 1.44B \\
\midrule
\multicolumn{2}{@{}l}{\emph{Training}} \\
Backbone / text encoder & MiniMax-H3 (init.) / frozen \\
Video & $432{\times}240$ then $864{\times}480$, 6--24\,fps, $\le$10\,s \\
Images & 512\,px then 1024\,px \\
Optimizer & AdamW, $\beta{=}(0.95,0.95)$, wd 0.01 \\
Learning rate & $1.5{\times}10^{-5}$, 1k warm-up, constant \\
Gradient clip / precision / EMA & 1 / bf16 / 0.999 \\
Loss & $\mathbf{x}_0$ MSE + 0.1 LPIPS + 0.01 DINOv2 ($t{\le}0.7$) \\
Timestep shift & $\sqrt{HW\min(T,4)/8192}$, cap 6 \\
Caption dropout & 0.05 \\
Steps / hardware & 35k / 32 H200 \\
\midrule
\multicolumn{2}{@{}l}{\emph{Sampling}} \\
Solver / steps & Euler / 50 \\
CFG / shift & 3 / 10.5 \\
Negative prompt & empty \\
\bottomrule
\end{tabular}}
\caption{\textbf{Hyperparameters} of PPV-H3.}
\label{tab:supp_hparams}
\end{table}


\paragraph{Token budget.}
For a clip of $T$ frames at $H{\times}W$, frame-wise pixel patches give
$N_sT$ tokens with $N_s{=}HW/p^2$. A typical latent pipeline (3D VAE with
$4{\times}8{\times}8$ downsampling and $2{\times}2$ patchify) gives
$(1{+}\lfloor(T{-}1)/4\rfloor)\,N_s$ tokens, which still grows linearly with
$T$. PPV gives $N_s(1{+}K_m)$, independent of $T$. Tab.~\ref{tab:supp_tokens}
lists the counts for $p{=}16$, $K_m{=}16$; because attention cost is quadratic
in the sequence length, the gap grows faster than the token ratio.



%% file: figures/system/fig_detailhead.tex
\begin{tikzpicture}

\begin{scope}[shift={(0,5.2)}]
  \node[lab] at (0,1.3) {(a) Linear tile head};
  \foreach \i in {0,1,2}{\foreach \j in {0,1,2}{
    \node[dblk, minimum width=0.24cm, minimum height=0.24cm, inner sep=0pt]
      at (0.3+0.26*\i, -0.26+0.26*\j) {};}}
  \node[note, anchor=north] at (0.56,-0.52) {decoder tokens};
  \node[plainbox, minimum height=0.95cm, text width=0.85cm] (lin) at (2.0,0) {linear\\$D\!\to\!3p^2$};
  \draw[arr] (1.05,0) -- (lin.west);
  \begin{scope}[shift={(3.0,0)}]
    \foreach \i in {0,1,2}{\foreach \j in {0,1,2}{
      \fill[cgreen!18] (0.3*\i,-0.45+0.3*\j) rectangle ++(0.3,0.3);}}
    \foreach \i in {0,1,2,3}{
      \draw[red, line width=0.5pt] (0.3*\i,-0.45) -- (0.3*\i,0.45);
      \draw[red, line width=0.5pt] (0,-0.45+0.3*\i) -- (0.9,-0.45+0.3*\i);}
  \end{scope}
  \draw[arr] (lin.east) -- (2.95,0);
  \node[note, anchor=north, align=center, text width=3.4cm] at (2.2,-0.95)
    {one $p{\times}p$ RGB tile per token\\\textcolor{red}{every patch border is a seam}};
\end{scope}

\begin{scope}[shift={(4.7,5.2)}]
  \node[lab] at (0,1.3) {(b) Detail head (ours) --- the head \emph{is} the decoder};
  \foreach \i in {0,1,2}{\foreach \j in {0,1,2}{
    \node[dblk, minimum width=0.24cm, minimum height=0.24cm, inner sep=0pt]
      at (0.3+0.26*\i, -0.26+0.26*\j) {};}}
  \node[note, anchor=north] at (0.56,-0.52) {decoder tokens};
  \node[newbox, minimum height=0.95cm, text width=1.25cm] (ada) at (2.03,0)  {RMSNorm\\$+$ AdaLN$(t)$};
  \node[newbox, minimum height=0.95cm, text width=0.95cm] (prj) at (3.59,0)  {proj\\$D\!\to\!768$};
  \node[newbox, minimum height=0.95cm, text width=1.15cm] (tcv) at (5.20,0)  {temporal\\conv, 3 taps};
  \node[plus] (pl1) at (6.16,0) {};
  \node[newbox, minimum height=0.95cm, text width=1.05cm] (scv) at (7.22,0)  {spatial\\conv $3{\times}3$};
  \node[plus] (pl2) at (8.13,0) {};
  \node[newbox, minimum height=0.95cm, text width=1.50cm] (ups) at (9.41,0)  {upsample stage\\$\times\log_2 p=4$};
  \node[newbox, minimum height=0.95cm, text width=1.00cm] (cot) at (11.13,0) {conv $3{\times}3$\\$\to$ RGB};
  \begin{scope}[shift={(12.0,0)}]
    \foreach \i in {0,...,5}{\foreach \j in {0,...,5}{
      \fill[cgreen!18] (0.15*\i,-0.45+0.15*\j) rectangle ++(0.15,0.15);}}
    \draw[cgreen, line width=0.5pt] (0,-0.45) rectangle (0.9,0.45);
  \end{scope}
  \foreach \a/\b in {ada/prj,prj/tcv,tcv/pl1,pl1/scv,scv/pl2,pl2/ups,ups/cot}{\draw[arr] (\a) -- (\b);}
  \draw[arr] (1.05,0) -- (ada.west);
  \draw[arr] (cot.east) -- (11.95,0);
  \fill[ink] (4.34,0) circle (0.035);
  \draw[arr] (4.34,0) -- (4.34,0.74) -| (pl1.north);
  \fill[ink] (6.46,0) circle (0.035);
  \draw[arr] (6.46,0) -- (6.46,0.74) -| (pl2.north);
  \node[note, anchor=north, align=center, text width=3.2cm] at (9.41,-0.95) {$768\!\to\!384\!\to\!192\!\to\!96\!\to\!64$ channels};
  \node[note, anchor=north, align=center, text width=1.5cm, text=cgreen] at (12.45,-0.95) {full resolution,\\no fixed grid};
\end{scope}

\node[note, anchor=north west, align=left, text width=17.3cm] at (0,3.55)
  {The linear tile of (a) is removed entirely rather than corrected: eight correction branches added on top
   of it, at up to $4\times$ capacity and $4\times$ training length, all parked at the uncorrected block score.};

\begin{scope}[shift={(1.1,1.45)}]
  \node[lab] at (-1.0,1.25) {(c) One upsample stage};
  \node[note, text width=0.6cm] (uin) at (0.3,0) {in\\$c$ ch.};
  \node[newbox, minimum height=0.85cm, text width=1.30cm] (uc) at (1.750,0) {conv $3{\times}3$\\$c\!\to\!4c'$};
  \node[newbox, minimum height=0.85cm, text width=1.35cm] (ps) at (3.535,0) {PixelShuffle\\$\times 2$};
  \node[plainbox, minimum height=0.85cm, text width=0.55cm] (si) at (4.945,0) {SiLU};
  \node[newbox, minimum height=0.85cm, text width=1.30cm] (rf) at (6.430,0) {refine $3{\times}3$\\$+$ SiLU};
  \node[plus] (ad) at (7.465,0) {};
  \node[note, anchor=west, align=left, text width=0.95cm] (uout) at (7.70,0) {out\\$c'$ ch.};
  \foreach \a/\b in {uin/uc,uc/ps,ps/si,si/rf,rf/ad,ad/uout}{\draw[arr] (\a) -- (\b);}
  \fill[ink] (5.50,0) circle (0.035);
  \draw[arr] (5.50,0) -- (5.50,0.76) -| (ad.north);
  \node[note, anchor=north, align=center, text width=3.6cm] at (4.0,-0.62) {$c'=\max(64,\,c/2)$, twice the size};
  \node[note, anchor=north west, align=left, text width=6.6cm] at (9.00,0.62)
    {The convolution predicts four channels per output position and the shuffle spreads them over a
     $2{\times}2$ block, so each output pixel is produced from a neighbourhood of tokens instead of being
     owned by one of them. Four such stages take the token grid to full resolution.};
\end{scope}

\end{tikzpicture}

%% file: figures/system/fig_branch.tex
\begin{tikzpicture}

\begin{scope}[shift={(0,5.2)}]
  \node[lab] at (0,1.35) {(a) Video ($T'>1$)};
  \foreach \k in {3,2,1,0}{
    \pgfmathsetmacro{\o}{0.08*\k}
    \draw[fill=nfill, draw=muted, line width=0.4pt] (\o,\o-0.42) rectangle ++(0.72,0.44);}
  \node[note, anchor=north] at (0.5,-0.58) {noisy video $\mathbf{V}_t$\\$T$ frames};
  \node[ppbox, minimum height=0.68cm, text width=1.45cm] (ce) at (2.8,0.52)  {content enc.\\(no PE)};
  \node[ppbox, minimum height=0.68cm, text width=1.45cm] (me) at (2.8,-0.52) {motion enc.\\(RoPE)};
  \draw[carr] (1.02,0.06)  -- (ce.west);
  \draw[marr] (1.02,-0.06) -- (me.west);
  \draw[carr] (ce.south) -- node[note, anchor=west, pos=0.42] {$\bar{\mathbf{c}}_n$} (me.north);
  \fill[cblue!30, draw=cblue, line width=0.45pt] (4.575,0.19) rectangle (5.525,0.41);
  \foreach \i/\dx in {0/0, 1/0.04, 2/0.08}{
    \fill[corange!25, draw=corange, line width=0.4pt]
      (4.575+\dx,-0.06-0.14*\i) rectangle (5.525+\dx,0.12-0.14*\i);}
  \draw[carr] (ce.east) -- ++(0.3,0) |- (4.575,0.30);   
  \draw[marr] (me.east) -- ++(0.3,0) |- (4.575,0.03);   
  \node[note, anchor=north, align=center, text width=2.7cm] at (5.35,-0.45)
    {\textcolor{cblue}{1 content} $+$ \textcolor{corange}{$K_m$ motion}\\per column, independent of $T$};
  \node[backbone, minimum height=0.68cm, text width=0.85cm] (dit) at (7.0,0.05) {video\\DiT};
  \draw[arr] (5.65,0.05) -- (dit.west);
  \node[plainbox, minimum height=0.68cm, text width=1.85cm] (kv) at (9.7,0.05)
    {KV $=f_d([\bar{\mathbf{c}}\Vert\mathbf{M}])$\\at $\bar s_k$};
  \node[ppbox, minimum height=0.68cm, text width=1.8cm] (de) at (12.7,0.05)
    {decoder, queries\\at frame times $s_i$};
  \draw[arr] (dit.east) -- (kv.west); \draw[arr] (kv.east) -- (de.west);
  \node[newbox, minimum height=0.68cm, text width=0.7cm] (dh) at (14.95,0.05) {detail\\head};
  \draw[arr] (de.east) -- (dh.west);
  \begin{scope}[shift={(15.95,0.05)}]
    \foreach \k in {3,2,1,0}{
      \pgfmathsetmacro{\o}{0.08*\k}
      \draw[fill=cgreen!15, draw=cgreen, line width=0.4pt] (\o,\o-0.42) rectangle ++(0.72,0.44);}
  \end{scope}
  \draw[arr] (dh.east) -- (15.90,0.05);
  \node[note, anchor=north] at (16.45,-0.53) {$T$ frames};
\end{scope}

\begin{scope}[shift={(0,2.1)}]
  \node[lab] at (0,1.35) {(b) Still image ($T'=1$) --- the same weights, with the motion path idle};
  \draw[fill=nfill, draw=muted, line width=0.4pt] (0,-0.22) rectangle ++(0.72,0.44);
  \node[note, anchor=north] at (0.36,-0.38) {noisy image $\mathbf{I}_t$\\1 frame};
  \node[ppbox,  minimum height=0.68cm, text width=1.45cm] (ce2) at (2.8,0.52)  {content enc.\\(no PE)};
  \node[offbox, minimum height=0.68cm, text width=1.45cm] (me2) at (2.8,-0.52) {motion enc.\\not called};
  \draw[carr] (0.78,0.08)  -- (ce2.west);
  \draw[garr] (0.78,-0.08) -- (me2.west);
  \fill[cblue!30, draw=cblue, line width=0.45pt] (4.575,-0.11) rectangle (5.525,0.11);
  \draw[carr] (ce2.east) -- ++(0.3,0) |- (4.575,0);
  \node[note, anchor=north, align=center, text width=2.5cm] at (5.35,-0.25)
    {\textcolor{cblue}{1 content} only,\\$K=1$ per column};
  \node[backbone, minimum height=0.68cm, text width=0.85cm] (dit2) at (7.0,0) {video\\DiT};
  \draw[arr] (5.57,0) -- (dit2.west);
  \node[plainbox, minimum height=0.68cm, text width=1.85cm] (kv2) at (9.7,0)
    {KV $=$ content, $\bar s=0$\\(atemporal)};
  \node[ppbox, minimum height=0.68cm, text width=1.8cm] (de2) at (12.7,0) {decoder, one query\\at $s_0$};
  \draw[arr] (dit2.east) -- (kv2.west); \draw[arr] (kv2.east) -- (de2.west);
  \node[newbox, minimum height=0.68cm, text width=0.7cm] (dh2) at (14.95,0) {detail\\head};
  \draw[arr] (de2.east) -- (dh2.west);
  \draw[fill=cgreen!15, draw=cgreen, line width=0.4pt] (15.95,-0.22) rectangle ++(0.72,0.44);
  \draw[arr] (dh2.east) -- (15.90,0);
  \node[note, anchor=north] at (16.31,-0.38) {1 frame};
\end{scope}

\node[note, anchor=north west, align=left, text width=17.0cm] at (0,0.62)
  {No module, parameter or loss term is image-specific. With a single frame the motion encoder has no temporal
   context to read, so the latent is the content token alone and the decoder cross-attends it with its time phase
   set to zero; images and video are trained together in one schedule.};

\end{tikzpicture}